\documentclass[letterpaper]{article} 
\usepackage{aaai2027}  
\usepackage[hyphens]{url}  
\usepackage{graphicx} 
\usepackage{natbib}  
\usepackage{caption} 
\usepackage{algorithm}
\usepackage{xspace}
\usepackage{algorithmic}
\usepackage{amsmath}
\usepackage{amsfonts}

\usepackage{newfloat}
\usepackage{listings}
\DeclareCaptionStyle{ruled}{labelfont=normalfont,labelsep=colon,strut=off} 
\floatstyle{ruled}
\newfloat{listing}{tb}{lst}{}
\floatname{listing}{Listing}

\usepackage{booktabs}

\usepackage{booktabs}
\usepackage{multirow}

\newcommand{\methodName}{$Tomori$\xspace}
\AtBeginDocument{\let\autoref\ref}
\title{\methodName: Constraining Sparse-view Tomography with Geometry-preserving Gaussian Refinement}
\author {
    Linrui Dai\textsuperscript{\rm 1,2}\corresponding\quad
    Jinxiu Liang\textsuperscript{\rm 2}\quad
    Chu Zhou\textsuperscript{\rm 2}\quad
    Wangze Xu\textsuperscript{\rm 1,2}\quad
    Mae Yamaguchi\textsuperscript{\rm 1,2}\\
    I-Chao Shen\textsuperscript{\rm 1}\quad
    Takashi Ijiri\textsuperscript{\rm 3}\quad
    Imari Sato\textsuperscript{\rm 1,2}
}
\affiliations {
    \textsuperscript{\rm 1}The University of Tokyo\quad
    \textsuperscript{\rm 2}National Institute of Informatics\quad
    \textsuperscript{\rm 3}Shibaura Institute of Technology\\
}

\begin{document}

\twocolumn[{%
\renewcommand\twocolumn[1][]{#1}%
\maketitle
\centering
\includegraphics[width=0.8\linewidth]{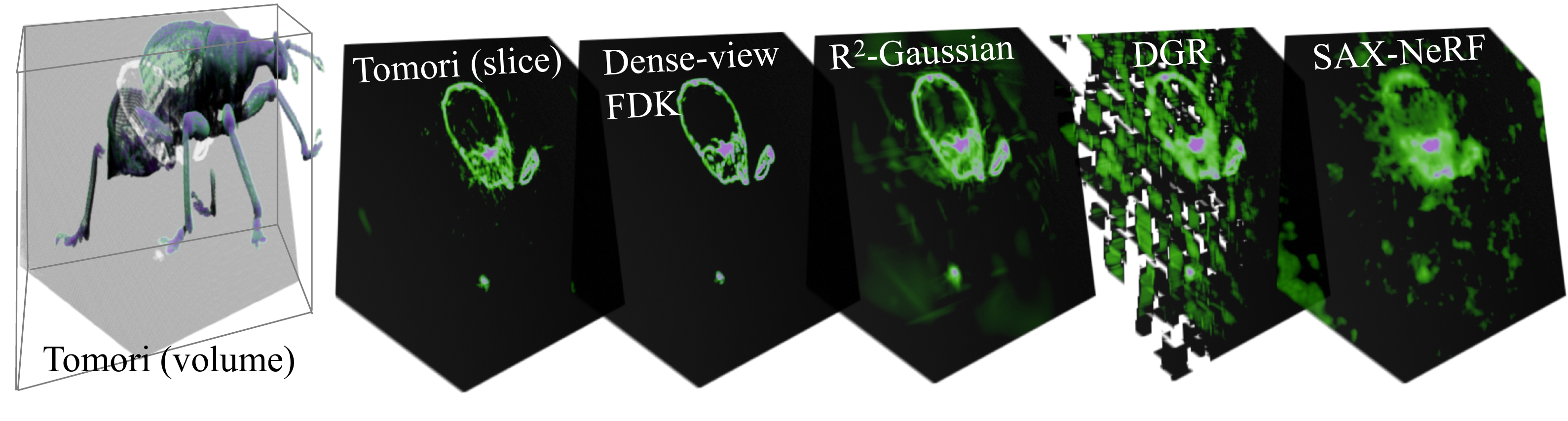}
\captionof{figure}{\textbf{Sparse-view computed tomography.} Representative slice-view comparisons of our method (\methodName), dense-view (600 views) FDK~\cite{feldkamp1984practical} reference, and state-of-the-art R$^2$-Gaussian~\cite{zha2024r}, DGR~\cite{wu2025discretized}, and SAX-NeRF~\cite{cai2024structure} on a captured scene with 15 input views.}
\label{fig:teaser}
\vspace{5mm}
}]
\makeatletter
\begingroup
\renewcommand{\thefootnote}{\fnsymbol{footnote}}
\footnotetext[1]{Corresponding author, mailto:o-o111@g.ecc.u-tokyo.ac.jp.}
\renewcommand{\thefootnote}{}
\footnotetext{\copyright@text}
\endgroup
\makeatother

\begin{abstract}
Unlike RGB imaging, transmissive modalities such as X-ray CT provide no occlusion or depth-ordering cues for localizing scene structure. Under sparse views, reconstruction becomes severely under-constrained, since multiple primitive configurations are equally consistent with the observed projections. We observe, however, that these same sparse projections preserve coarse, low-frequency geometry reliably enough to guide the reconstruction of finer details. Motivated by this observation, we present \methodName, a novel sparse-view CT framework that distributes modeling capacity across structural granularities through multiple resolution levels. Within this representation, fine-scale primitives are anchored to more reliable coarse parents and progressively refined against band-limited projections of increasing bandwidth. We enforce consistency across scales through cross-level geometric constraints, and preserve this structure during adaptive densification and pruning through dedicated modules. Together, these designs restrict physically implausible primitive configurations without reliance on occlusion cues, dense-view measurements or data-driven priors. Across synthetic and captured scenes under multiple scanner geometries, \methodName achieves statistically significant performance gains, suppressing sparse-view artifacts while preserving fine structural detail.
\end{abstract}
\begin{links}
    \link{Code}{https://github.com/OvO1111/tomori}
    \link{Datasets}{https://github.com/OvO1111/tomori}
\end{links}
\section{Introduction}

Reconstructing scenes from sparse-view computed tomography (CT) is a challenging inverse problem arising from the need to reduce radiation exposure, shorten acquisition time, and handle object motion~\cite{howells2009assessment,zheng2023ultrasparse}. Recently, 3D Gaussian Splatting~\cite{kerbl20233dgs} (3DGS) has emerged as a compelling paradigm for novel-view synthesis and 3D reconstruction from sparse measurements, owing to its explicit geometric representation and differentiable rendering. Its success, however, relies on the visible-light image formation, where occlusion and depth ordering naturally localize each observation to the surfaces that produced it, thereby strongly constraining the reconstruction. CT follows a fundamentally different imaging process: each detector pixel records the integrated attenuation along an entire X-ray path, collapsing all intensity and ordering information on that ray into a single value. Consequently, many distinct Gaussian configurations explain the same sparse projections equally well, and optimizers supervised solely by projection-consistency losses allow primitives to drift and accumulate along weakly observed directions. The resulting radial streaks, distorted boundaries, and unstable fine structures are symptoms of an unconstrained optimization process that is ill-suited to CT.

To mitigate this, current Gaussian-based sparse-view CT methods typically augment the optimization process with additional regularization, such as local smoothness~\cite{zha2024r,cai2024radiative}, material heuristics~\cite{wang2025xfield}, or improved initialization~\cite{yousaf2026towards}. Nevertheless, these methods still optimize a single, flat collection of high-capacity Gaussian primitives optimized directly against the sparse measurements. While such regularization constrains properties of the current reconstruction, it does not guide how new fine-scale Gaussian primitives are reshaped during optimization. As a result, such methods improve global reconstruction quality while still struggling to recover geometrically faithful detail (Figure~\ref{fig:teaser}). We refer to this limitation as a \textit{representation ambiguity} problem.

\begin{figure}[t]
    \centering
    \includegraphics[width=0.85\linewidth]{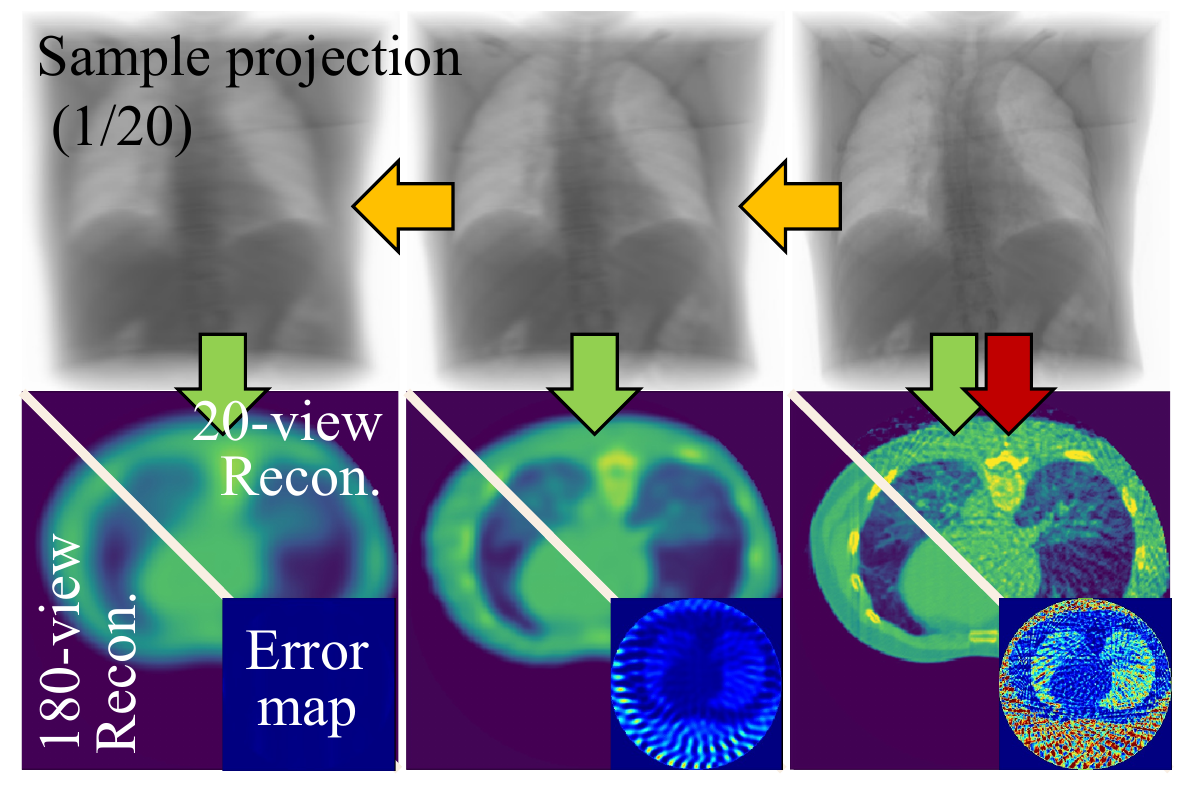}
    \caption{\textbf{Geometric stability.} Existing methods (\textit{e.g.}, OS-SART~\cite{wang2004ordered}, bottom) typically optimize directly against sampled projections (\textit{e.g.}, cone-beam, top), which leaves the reconstruction problem largely under-constrained in sparse settings (red arrow). However, for a fixed sparse angular sampling pattern, coarser structures (yellow arrows) require fewer angular samples to be stably constrained than fine-scale details, as shown by the error maps. \methodName leverages this coarse geometric support through a Gaussian hierarchy, using low-frequency cues to constrain fine-scale tomographic reconstruction (green arrows).}
    \label{fig:artifact}
\end{figure}

Resolving this ambiguity requires more than an additional penalty on a fully flexible high-resolution representation. Instead, we exploit a fundamental property of sparse-view CT: reconstruction reliability depends on spatial scale. For parallel-beam acquisition, the Fourier slice theorem~\cite{zhao2015generalized} shows that sparse angular sampling provides dense coverage of low-frequency components but leaves increasingly large gaps at higher frequencies. Consequently, coarse structures are much better constrained than fine-scale details. Although this argument is not exact for fan- and cone-beam geometries, as shown in Figure~\ref{fig:artifact}, the same coarse-to-fine stability remains a useful and empirically consistent  principle. 

A natural way to exploit this coarse-to-fine stability is to progressively introduce higher-frequency content as optimization proceeds, allowing the representation to refine fine-scale details only after the coarse structure has stabilized, as in frequency-continuation methods~\cite{yang2023freenerf,farooq2025optimized} for RGB scene reconstructions. This refinement strategy works well for visible-light imaging because occlusion naturally localizes each observation to its underlying surface. In CT, however, every Gaussian contributes to all X-ray paths that intersect it, so introducing unconstrained fine-scale primitives can readily alter the previously established coarse structure. Consequently, coarse geometry should not merely provide an initialization, but instead serve as a persistent structural anchor, with additional fine-scale degrees of freedom introduced only as refinements conditioned on that measurement-supported structure.

Building on this observation, we introduce \methodName, a \textit{geometry-preserving Gaussian refinement} framework for sparse-view tomography. Rather than optimizing all fine primitives as independent variables, we organize them as conditional refinements of coarser Gaussian anchors. Each coarse primitive delimits the structural region within which its children at the next resolution level may add local expressiveness. Cross-level moment alignment preserves the aggregate attenuation mass, center, and covariance of the parent, while projection-space support regularization prevents individual children from drifting beyond the parent-supported region. We further redesign Gaussian pruning and densification so that representational capacity can be redistributed without breaking these cross-level geometric relations.  By constraining the evolution of fine details with the coarse geometry that the measurements support more reliably, we not only stabilize the capacity distribution process without the help of occlusion cues, but also remove the reliance on pretrained priors~\cite{tang2025hisplat} and the need of dense input views~\cite{lu2024scaffold,kerbl2024hierarchical} in coarse-to-fine RGB counterparts.

Our contributions are summarized as follows:

\begin{itemize}
    \item \textbf{Physics-based representation ambiguity reduction:} Our paper introduces a way building on the underlying acquisition physics to reduce ambiguity when allocating modeling capacity in sparse-view CT reconstruction.
    \item \textbf{Geometry-preserving Refinement:} We introduce a coarse-to-fine Gaussian formulation that conditions fine-scale capacity growth on measurement-supported coarse geometry through cross-level moment alignment and projection-space support regularization.
    \item \textbf{Structure-preserving Capacity Adaptation:} We develop an adaptive control strategy that maintains cross-level geometric relations during Gaussian pruning and densification, allowing representational capacity to evolve without detaching fine details from coarse anchors.
\end{itemize}

Extensive experiments on synthetic and captured scenes demonstrate consistent improvements in sparse-view reconstruction and held-out projection synthesis, with particularly pronounced gains under highly sparse angular sampling.
\section{Related Work}
\begin{figure*}[t]
    \centering
    \includegraphics[width=0.97\linewidth]{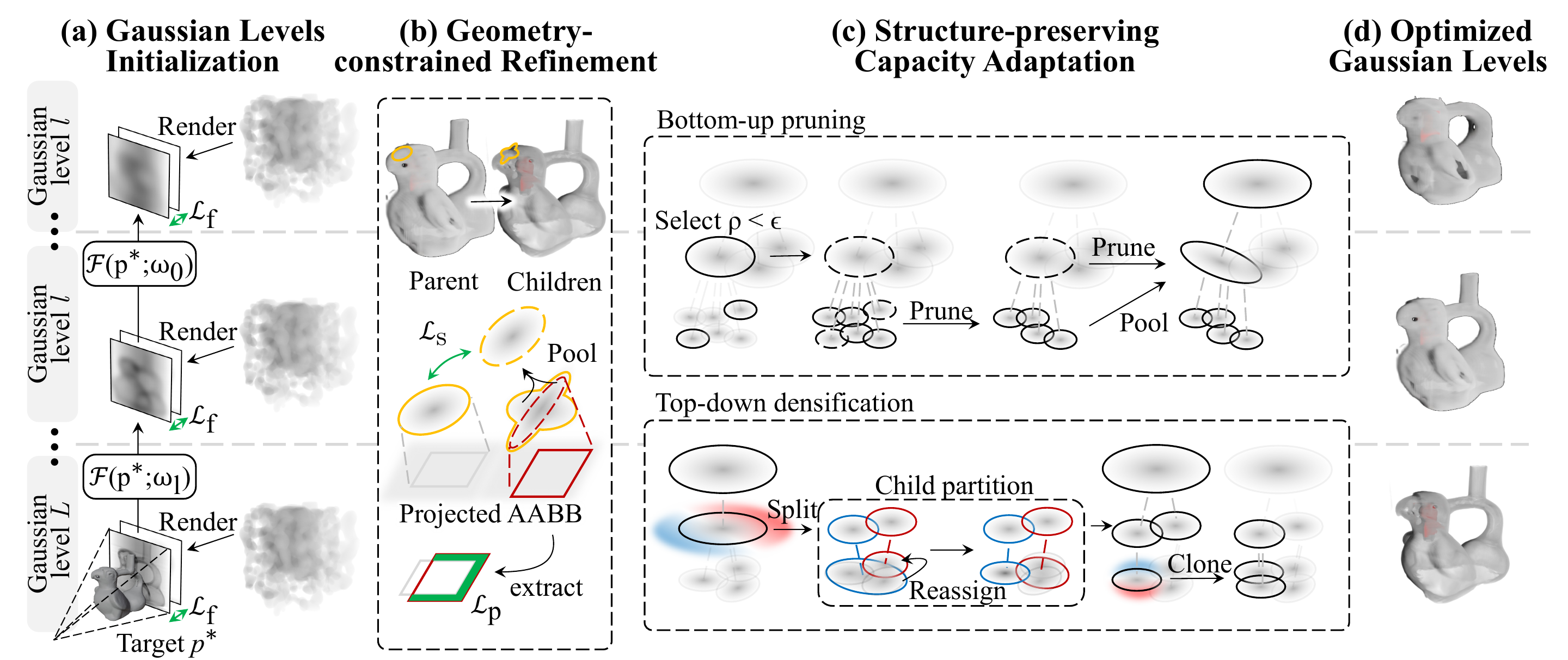}
    \caption{
    \textbf{Overview of \methodName.}
    \textbf{(a)} We instantiate $L$ levels, each supervised by a band-limited projection target $p^l=\mathcal{F}(p^*;\omega_l)$ with progressively increasing cutoff frequency. Coarser levels capture more stable low-frequency structure, while finer levels refine local detail.
    \textbf{(b)} To keep fine-scale primitives from drifting under sparse-view ambiguity, we impose two cross-level constraints. The cross-level alignment loss $\mathcal{L}_{\rm s}$ matches the aggregate density, center, and covariance of each child group to its parent, while the projection-space support regularization $\mathcal{L}_{\rm p}$ keeps individual children within the support of their parent under random probes. Each level is additionally optimized with a render fidelity term $\mathcal{L}_{\rm f}$ against its band-limited target.
    \textbf{(c)} A structure-preserving capacity adaptation module prunes and densifies primitives while maintaining parent-child consistency, allocating representation capacity to geometrically complex regions without breaking this parent-child structure.
    }
    \label{fig:method}
\end{figure*}
\paragraph{Sparse-view CT reconstruction.}
Classical tomographic reconstruction methods, such as FDK~\cite{feldkamp1984practical}, recover volumetric density from sufficiently sampled projections under known acquisition geometry~\cite{shepp1974fourier,kak2001principles}. When angular sampling is sparse, however, the inverse problem becomes severely ill-posed, producing streak artifacts, distorted boundaries, and loss of fine structures~\cite{anastasio2001comments,kudo2013image}. Iterative methods mitigate this issue with handcrafted regularizers~\cite{wang2004ordered,sidky2008image}, learned denoisers~\cite{anirudh2018lose,zang2021intratomo}, or plug-and-play priors~\cite{zhang2017learning}, but remain sensitive to initialization, angular coverage, and regularization strength. For well-characterized distributions such as medical CT, learned priors impose regularization against this ambiguity through sinogram completion~\cite{valat2023sinogram}, direct volume synthesis~\cite{pan2025draw,zhang2026x}, generative modeling~\cite{chung2023solving,xie2025dvg}, and hybrid methods that inject learned priors into neural or Gaussian-based representations~\cite{lin2024learning,lin2024c,su2026diffnr}. These approaches are effective when test data match the training distribution, but can degrade under novel object categories, scanner geometries, or acquisition protocols. More generally, neural radiance fields~\cite{zha2022naf,cai2024structure} and Gaussian representations~\cite{li20253dgr,zha2024r,cai2024radiative} have been adapted to CT via transmissive ray modeling~\cite{cai2024structure}, boundary-aware representation~\cite{wang2025xfield}, pose self-calibration~\cite{choi2026revisiting}, and discretized aggregation~\cite{wu2025discretized} to enable continuous volumetric modeling or explicit modeling from sparse projections. However, flat neural fields or independently optimized Gaussians can overfit observed views while producing spurious density or drifting geometry in unobserved directions.  Therefore, self-supervised sparse-view tomography for general-domain reconstruction remains highly under-constrained by the representation ambiguity: Since X-ray measurements integrate attenuation along entire rays, many spatial configurations can explain the same sparse projections.  \methodName addresses this ambiguity by organizing Gaussians into a geometrically aligned hierarchy, where fine primitives are refined under stable coarse geometry rather than optimized as independent degrees of freedom.

\paragraph{Regularized scene representations.}
Scene reconstruction from visible light has explored regularization from depth supervision~\cite{xiong2025sparsegs,li2024dngaussian,tang2025hisplat}, semantic priors~\cite{jain2021dietnerf,he2025see}, generative priors~\cite{kong2025generative,ni2025g4splat}, geometric consistency~\cite{niemeyer2022regnerf,kim2022infonerf}, and frequency regularization~\cite{yang2023freenerf,yu2024mip,farooq2025optimized}. These methods rely on dense-view inputs, depth maps, occlusion cues, or pretrained models that do not readily transfer to sparse-view computed tomography, where projections lack both surface visibility and depth ordering, and large-scale pretrained data priors are unavailable. Hierarchical representations are also widely used in neural rendering and 3DGS for level-of-detail control and efficient large-scene rendering~\cite{lu2024scaffold,kerbl2024hierarchical}, but their reliance on dense-view inputs restricts their downstream usages when the measurements are sparse. Self-supervised regularization methods~\cite{zhang2024cor,park2025dropgaussian} also proves useful to suppress variance and promote robustness. However, sparse-view CT errors are instead dominated by systematic undersampling bias, manifested as radial streak artifacts (Figure~\ref{fig:artifact}). Rather than compensating for view-dependent artifacts, \methodName addresses this bias by anchoring fine-scale optimization to stable coarse geometry, thereby constraining the reconstruction toward physically plausible solutions instead of data-consistent artifacts.
\section{Method}

\paragraph{Overview.} As shown in Figure~\ref{fig:method}, our method proceeds in three stages. We first organize Gaussian primitives across multiple structural granularities, whose coarser levels encode the stable low-frequency geometry recovered from band-limited projection components (Section~\ref{sec:3.2}). Finer-level primitives are then geometrically constrained to their coarser ancestors through cross-level constraints that enforce consistency both in 3D space and in 2D projections (Section~\ref{sec:3.3}). Finally, a structure-preserving capacity adaptation module prunes and densifies primitives while maintaining parent-child consistency (Section~\ref{sec:3.4}).

\subsection{Preliminaries}
 
\paragraph{Projection formation.}
In X-ray CT, the measured intensity follows the Beer-Lambert law~\cite{kak2001principles}. For a ray through a 3D attenuation field $f(\mathbf{x})$, the detector measurement is
\begin{equation}
    I = I_0 \exp\left(-\int_{\ell} f(\mathbf{x})\,\mathrm{d}\mathbf{x}\right),
\end{equation}
where $I_0$ is the incident intensity and $\ell$ denotes the X-ray path. After the standard logarithmic transform, each detector pixel records a line integral of the volume, $p=-\log(I/I_0)$. Such a projection provides no depth-ordering cues for surfaces, leaving sparse-view reconstruction under-constrained over a large solution space.
 
\paragraph{Tomographic Gaussians.}
We represent the scene with tomographic Gaussian primitives $\{G_i\}$, each parameterized by a density $\rho_i \in \mathbb{R}$, mean position $\boldsymbol{\mu}_i \in \mathbb{R}^3$, and covariance $\boldsymbol{\Sigma}_i \in \mathbb{S}_{++}^{3}$:
\begin{equation}
\label{eq:render}
    G_i(\mathbf{x}) = \rho_i \exp\left(
        -\tfrac{1}{2}(\mathbf{x} - \boldsymbol{\mu}_i)^\top
        \boldsymbol{\Sigma}_i^{-1}
        (\mathbf{x} - \boldsymbol{\mu}_i)
    \right).
\end{equation}
As in 3DGS, the covariance is factorized into a rotation and per-axis scaling during optimization. A projection $p(u,v)$ integrates all primitives along the camera ray with origin $\mathbf{o}$ and unit direction $\mathbf{d}$:
\begin{equation}
    p(u,v) = \sum_i \int_{-\infty}^{\infty} G_i(\mathbf{o} + t\mathbf{d})\,\mathrm{d}t.
\end{equation}
Attenuation field $f$ is recovered by summing primitive contributions at predefined voxel coordinates following~\cite{zha2024r}. Exact derivation and definition for $p$ and $f$ are provided in Appendix A.

\subsection{Gaussian Initialization}
\label{sec:3.2}

Sparse-view tomography is not uniformly ambiguous across spatial scales. Low-frequency components near the Fourier origin are sampled more densely and therefore constrain the overall object geometry reliably. In contrast, sparse angular sampling leaves large gaps in high-frequency regions of Fourier space, allowing many different fine-scale configurations to produce the same observed projections. For parallel-beam CT, this follows directly from the Fourier slice theorem~\cite{kak2001principles}: each projection constrains a central slice of the object's Fourier spectrum, and the angular spacing between sampled slices induces larger gaps at higher radial frequencies. For fan- and cone-beam geometries, the exact Fourier-slice interpretation no longer strictly applies; nevertheless, low-frequency projection components remain empirically more stable and provide useful coarse structural guidance, consistent with generalized spectral analyses of tomographic acquisition~\cite{zhao2015generalized}.

Motivated by this scale-dependent ambiguity, we organize Gaussian primitives into $L$ levels supervised by projection targets of progressively increasing bandwidth. Given sparse projections $p^* \in \mathbb{R}^{M \times (h \times w)}$ at $M$ view angles, we form filtered targets $p^l=\mathcal{F}(p^*;\omega_l)$ for $l=0,\ldots,L-1$, where $\mathcal{F}(\cdot;\omega_l)$ is a low-pass filter with cutoff $\omega_l$. Following the Nyquist-Shannon limit for sparse projections, we set the coarsest cutoff to $\omega_0=\frac{M}{\pi}$ and increase the bandwidth so that the resampling strides linearly,
\begin{equation}
    \omega_l  = \omega_0\frac{L-1}{(L-1)-l},
\qquad l = 0,\dots,L-2.
\end{equation}
so that $l=0$ captures coarse band-limited structure and $l=L-1$ recovers the full-resolution target with no frequency cutoff. This choice is further ablated in Appendix C.

We instantiate $L$ levels $\mathcal{G} = (\mathcal{G}^0, \ldots, \mathcal{G}^{L-1})$, optimizing each level against its target $p^l$. Adjacent levels are linked by parent-child pointers: each primitive at level $l-1$ maintains a child group at level $l$. At the start of optimization, these correspondences are one-to-one, such that each level maintain a randomly initialized but identical Gaussian set. During capacity adaptation (See Section~\ref{sec:3.4}), a parent may acquire multiple children as primitives split or clone. The more stable coarse levels thus act as a geometric scaffold for finer primitives, instead of letting each level optimize independently as an unconstrained set of independent primitives.

\subsection{Geometry-constrained Refinement}
\label{sec:3.3}
At each level, the rendering objective encourages consistency with the observed projections $p^l$. Fidelity alone, however, cannot prevent fine-scale primitives from drifting into physically implausible configurations along ray directions unconstrained by the sparse views. To address this ambiguity, we introduce two two complementary cross-level constraints: a moment-alignment term $\mathcal{L}_{\rm s}$ that matches each child group to its parent in aggregate density, center, and covariance, and a projection-space support term $\mathcal{L}_{\rm p}$ that keeps each individual child within the projected support of its parent. Together they let fine primitives refine local detail while remaining anchored to the more stable coarse geometry.

\paragraph{Cross-level alignment.}
Let $\mathcal{C}_i^l=\{G_j^l\}$ be the child group of parent $G_i^{l-1}$. We require its aggregate behavior to stay consistent with the parent, approximating the group by a single Gaussian $\mathcal{M}(\mathcal{C}_i^l)=G(\tilde{\rho}_i^l,\tilde{\boldsymbol{\mu}}_i^l,\tilde{\boldsymbol{\Sigma}}_i^l)$ through moment matching:
\begin{equation}
\label{eq:momentmatching}
\begin{array}{c}
    \tilde{\rho}_i^l = \sum_j w_j^l \rho_j^l, \qquad
    \tilde{\boldsymbol{\mu}}_i^l = \sum_j w_j^l \boldsymbol{\mu}_j^l, \\[2pt]
    \tilde{\boldsymbol{\Sigma}}_i^l = \sum_j w_j^l \!\left(
        \boldsymbol{\Sigma}_j^l +
        (\boldsymbol{\mu}_j^l - \tilde{\boldsymbol{\mu}}_i^l)
        (\boldsymbol{\mu}_j^l - \tilde{\boldsymbol{\mu}}_i^l)^\top
    \right).
\end{array}
\end{equation}
The normalized weights $w_j^l = \bar{w}_j^l/\sum_k \bar{w}_k^l$ are proportional to each child's integrated mass $\bar{w}_j^l = \rho_j^l |\boldsymbol{\Sigma}_j^l|^{1/2}$, giving greater influence to primitives that contribute more attenuation.

We measure the parent-child discrepancy in both geometry and density. Similarity between two Gaussian sets is evaluated on their first and second moments: The first-moment term uses a regularized Mahalanobis distance~\cite{mahalanobis1936generalized} with symmetrized covariance $\bar{\boldsymbol{\Sigma}} = \tfrac{1}{2}(\boldsymbol{\Sigma}_i^{l-1} + \tilde{\boldsymbol{\Sigma}}_i^l)$; the second-moment term uses the log-determinant of the Bhattacharyya distance~\cite{bhattacharyya1943measure}. A small scene-scale regularizer $\delta I$ is added to prevent instability when covariances become near-singular:
\begin{equation}
\label{eq:d}
\begin{split}
    d =&
    \tilde{w}\,\left(\tfrac{1}{8}\Delta\boldsymbol{\mu}^\top
    (\bar{\boldsymbol{\Sigma}}+\delta I)^{-1}
    \Delta\boldsymbol{\mu}+\tfrac{1}{2}\ln\frac{|\bar{\boldsymbol{\Sigma}}|}{\sqrt{|\boldsymbol{\Sigma}_i^{l-1}||\tilde{\boldsymbol{\Sigma}}_i^l|}}\right)\\
    &+ \|\rho_i^{l-1} - \tilde{\rho}_i^l\|_2^2,\\
\end{split}
\end{equation}
where $\Delta\boldsymbol{\mu} = \boldsymbol{\mu}_i^{l-1} - \tilde{\boldsymbol{\mu}}_i^l$ and $\tilde{w}$ balances the numerical scales of the geometric and density terms. The cross-level alignment loss is then
\begin{equation}
    \mathcal{L}_\mathrm{s} =
    \frac{1}{\sum_{l=1}^{L-1}|\mathcal{G}^l|}
    \sum_{l=1}^{L-1}\sum_i
    d\!\left(G_i^{l-1},\,\mathcal{M}(\mathcal{C}_i^l)\right),
\end{equation}

\begin{figure}[t]
    \centering
    \includegraphics[width=0.9\linewidth]{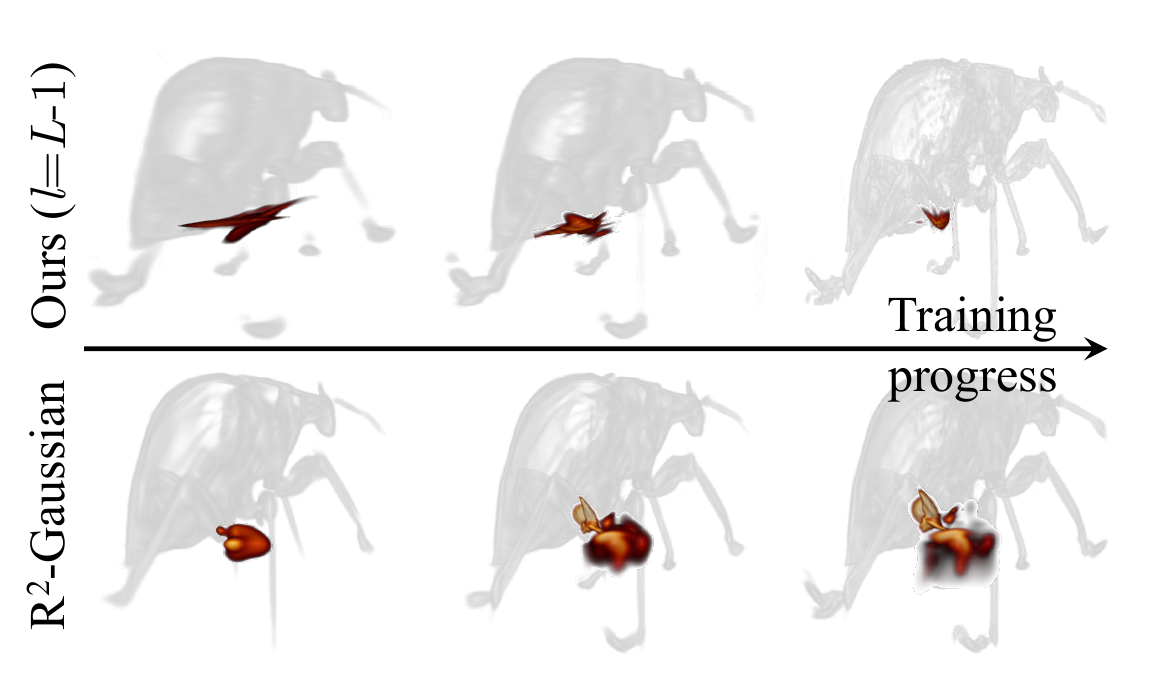}
    \caption{\textbf{Evolution of a Gaussian cluster during training.} We compare the optimization behavior of our method (top) with R$^2$-Gaussian (bottom). For R$^2$-Gaussian, primitives gradually disperse without preserving coherent geometric structure. In contrast, our geometry-constrained optimization guides the cluster to refine consistently, producing primitives that better conform to the local geometries.}
    \label{fig:progress}
\end{figure}

\paragraph{Projection-space regularization.}
Moment alignment constrains a child group only in aggregate; individual children may still spread beyond the parent's region while their pooled moments stay consistent. We therefore add a support regularizer acting on each child. A parent represents a coarse support region within which its children should refine local detail. Testing containment between anisotropic 3D ellipsoids directly is costly and unstable, so we enforce support consistency in the projection space. Since Gaussians have infinite support, we define a finite $\epsilon$-support ellipsoid
\begin{equation}
    e(G;\epsilon) = \left\{ \mathbf{x}:
    (\mathbf{x}-\boldsymbol{\mu})^\top \boldsymbol{\Sigma}^{-1}
    (\mathbf{x}-\boldsymbol{\mu})
    \leq -2\log\tfrac{\epsilon}{\rho} \right\}.
\end{equation}
We reuse $\epsilon$ later as the pruning threshold so that only primitives with $\rho \geq \epsilon$ are considered and the support is well defined.

To keep the computation efficient, we bound each support by its 3D axis-aligned box $\mathcal{B}(G;\epsilon)$ and project the box onto the detector plane under a probe direction $\boldsymbol{\pi}$. With $p_{\boldsymbol{\pi}}(\cdot)$ the projection and $S(\cdot)$ the area of the resulting 2D polygon, the containment score is
\begin{equation}
\label{eq:projective_containment}
    m(G_i^{l-1},G_j^l)
    =
    \frac{
    S\!\left(
    p_{\boldsymbol{\pi}}\!\left(\mathcal{B}(G_i^{l-1};\epsilon)\right)
    \cap
    p_{\boldsymbol{\pi}}\!\left(\mathcal{B}(G_j^l;\epsilon)\right)
    \right)
    }{
    S\!\left(
    p_{\boldsymbol{\pi}}\!\left(\mathcal{B}(G_j^l;\epsilon)\right)
    \right)
    }.
\end{equation}
This asymmetric ratio pushes each child's support inside the parent's while leaving the parent free to match the coarser geometry. The regularizer penalizes deviation from full containment in expectation over uniformly sampled probe directions $\boldsymbol{\pi}$ around the volume,
\begin{equation}
    \mathcal{L}_\mathrm{p} =
    \frac{1}{\sum_{l=1}^{L-1}\sum_i|\mathcal{C}^l_i|}
    \mathbb{E}_{\boldsymbol{\pi}}
    \sum_{l=1}^{L-1}\sum_i\sum_{G_j^l\in\mathcal{C}_i^l}
    \bigl(1 - m(G_i^{l-1}, G_j^l)\bigr).
\end{equation}

\paragraph{Render fidelity.}
The cross-level terms regularize structure, but each level must also remain consistent with the measurements. We supervise the projection of level $l$, $p(\mathcal{G}^l)$ from Equation~\ref{eq:render}, with its band-limited target $p^l$:
\begin{equation}
    \mathcal{L}_{\rm f}
    =
    \sum_{l=0}^{L-1}
    \left\|p(\mathcal{G}^l) -p^l\right\|_2^2
    +
    \left(1-\text{\textsc{SSIM}}(p(\mathcal{G}^l),p^l)\right).
\end{equation}
The finest level is supervised by the full-resolution sparse projections and coarser levels by progressively more band-limited targets, giving each level a physically grounded constraint at its intended structural scale.

\paragraph{Total loss.}
The full objective combines render fidelity with the two cross-level constraints,
\begin{equation}
    \mathcal{L} =
    \lambda_1\mathcal{L}_\mathrm{s} +
    \lambda_2\mathcal{L}_\mathrm{p} +
    \mathcal{L}_{\rm f},
\end{equation}
where $\lambda_{\rm 1}$ and $\lambda_{\rm 2}$ control the strengths of cross-level alignment and projection-space regularization. We also apply stop-gradient to parent Gaussians $G_{i}^{l-1}$ in $\mathcal{L}_{\rm s}$ and $\mathcal{L}_{\rm p}$.

\subsection{Structure-preserving Capacity Adaptation}
\label{sec:3.4}
Standard Gaussian pruning and densification can break the parent-child correspondences that underpin our refinement process. We therefore adapt these operations so that the primitive population can evolve during optimization while parent-child consistency is preserved.

\begin{table*}[!t]
    \centering
    \Huge
    \setlength{\tabcolsep}{0.5mm}
    \caption{\textbf{Quantitative evaluations of tomographic reconstruction and novel view synthesis on synthetic scenes.}}
    \label{tab:syn1}
    \setlength{\tabcolsep}{2mm}
    \resizebox{0.9\linewidth}{!}{
    \begin{tabular}{l ccc ccc ccc ccc ccc ccc}
    \toprule
    Task     &  \multicolumn{9}{c}{Tomographic Reconstruction}  & \multicolumn{9}{c}{Novel View Synthesis} \\
    \cmidrule(lr){2-10}\cmidrule(lr){11-19}
    View count & \multicolumn{3}{c}{15} & \multicolumn{3}{c}{30} & \multicolumn{3}{c}{45} & \multicolumn{3}{c}{15} & \multicolumn{3}{c}{30} & \multicolumn{3}{c}{45}  \\
    \cmidrule(lr){2-4}\cmidrule(lr){5-7}\cmidrule(lr){8-10}\cmidrule(lr){11-13}\cmidrule(lr){14-16}\cmidrule(lr){17-19}
    Metric & Ps$^\uparrow$ & Sm$^\uparrow$ & Lp$^\downarrow$  & Ps$^\uparrow$ & Sm$^\uparrow$ & Lp$^\downarrow$ & Ps$^\uparrow$ & Sm$^\uparrow$ & Lp$^\downarrow$ & Ps$^\uparrow$ & Sm$^\uparrow$ & Lp$^\downarrow$ & Ps$^\uparrow$ & Sm$^\uparrow$ & Lp$^\downarrow$ & Ps$^\uparrow$ & Sm$^\uparrow$ & Lp$^\downarrow$  \\\cmidrule(lr){1-19}
    OS-SART&16.5&0.45&0.54&23.8&0.62&0.39&30.4&0.86&0.21&15.9&0.45&0.58&20.8&0.67&0.26&30.4&0.89&0.09 \\
    SAX-NeRF&22.2&0.48&0.53&25.0&0.67&0.37&32.5&0.90&0.21&22.9&0.84&0.32&27.6&0.93&0.10&34.9&0.94&0.04\\
    R$^2$-Gaussian&22.0&0.57&0.47&27.2&0.74&0.29&34.0&0.94&0.15&25.8&0.86&0.19&29.4&0.93&0.08&34.7&0.95&0.03\\
    3DGR-CT&18.9&0.52&0.45&26.8&0.69&0.31&32.3&0.93&0.18&23.2&0.80&0.23&26.5&0.88&0.17&32.0&0.95&0.04 \\
    X-Field&18.6&0.44&0.56&22.0&0.58&0.41&29.9&0.88&0.24&20.4&0.67&0.48&24.1&0.84&0.21&32.9&0.92&0.08 \\
    DGR&22.7&0.53&0.48&29.9&0.77&0.27&33.7&0.96&0.13&25.9&0.88&0.17&25.6&0.87&0.21&33.9&0.95&0.06 \\
    \methodName&\textbf{25.5}**&\textbf{0.66}**&\textbf{0.44}*&\textbf{29.9}&\textbf{0.80}*&\textbf{0.25}*&\textbf{36.0}**&\textbf{0.96}*&\textbf{0.12}*&\textbf{27.6}**&\textbf{0.90}**&\textbf{0.14}**&\textbf{32.4}*&\textbf{0.94}&\textbf{0.03}*&\textbf{37.5}**&\textbf{0.97}**&\textbf{0.02}* \\
    \bottomrule
    \end{tabular}}
    
\end{table*}

\paragraph{Bottom-up pruning.} 
We prune primitives according to density using a bottom-up traversal from the finest level to the coarsest level. A leaf primitive is removed if its density satisfies $\rho_i < \epsilon$. For an intermediate primitive, we avoid directly removing the node if it still has valid descendants, because doing so would detach fine-level structure from the hierarchy. Instead, we recompute its parameters by moment matching over its remaining children using Equation~\autoref{eq:momentmatching}. Since our bottom-up approach ensures each remaining children must satisfy the density threshold, their aggregated result should also have a density strictly larger than $\epsilon$. Parents with no valid descendants are removed. This procedure removes low-contribution primitives while preserving structural paths that constrain fine-level details (Figure~\autoref{fig:method}(c), top).

\paragraph{Top-down densification.}
Densification is triggered when a primitive's accumulated projection-space gradient magnitude exceeds a predefined threshold. Following the split/clone strategy of 3DGS, compact primitives with large gradients are cloned and spatially large ones are split along their principal axis, proceeding from coarse to fine levels. When a primitive is cloned, its descendant subtree is duplicated together with its parameters and optimizer statistics. When it is split, its children must be reassigned to the two resulting siblings $G_a^l$ and $G_b^l$. Given their original child set $\mathcal{C}_{ab}^{l}$, we partition it by minimizing cross-level moment discrepancy 
$
    D=
    d\left(G_a^l,\mathcal{M}(\mathcal{P})\right)
    +
    d\left(G_b^l,\mathcal{M}(\mathcal{C}_{ab}^{l} \setminus \mathcal{P})\right),
$
where $\mathcal{P}$ and $\mathcal{C}_{ab}^{l} \setminus \mathcal{P}$ are the two child partitions. We initialize the partition by spatial proximity and greedily swap children until no swap further reduces $D$, preserving local parent-child structure while allocating additional primitives to regions with high reconstruction error (Figure~\ref{fig:method}(c), bottom).

We apply these capacity adaptation steps at fixed training intervals following current attempts~\cite{li20253dgr,wu2025discretized}. this delayed schedule lets each configuration converge before the topology changes, reducing instability from rapidly shifting parent-child assignments. A global primitive budget bounds computational cost, within which adaptive control redistributes representation capacity from low-contribution regions to geometrically complex or poorly fitted ones while maintaining parent-child consistency. The result is thus not merely a multi-scale organization of primitives: it reshapes the optimization landscape by tying poorly constrained fine-scale degrees of freedom to more stable coarse-scale structure. As shown in Figure~\ref{fig:progress}, compared with an unconstrained Gaussian baseline~\cite{zha2024r}, \methodName yields primitive clusters that stay spatially coherent while progressively refining the underlying local geometry.

\begin{figure*}[t]
    \centering
    \includegraphics[width=0.9\linewidth]{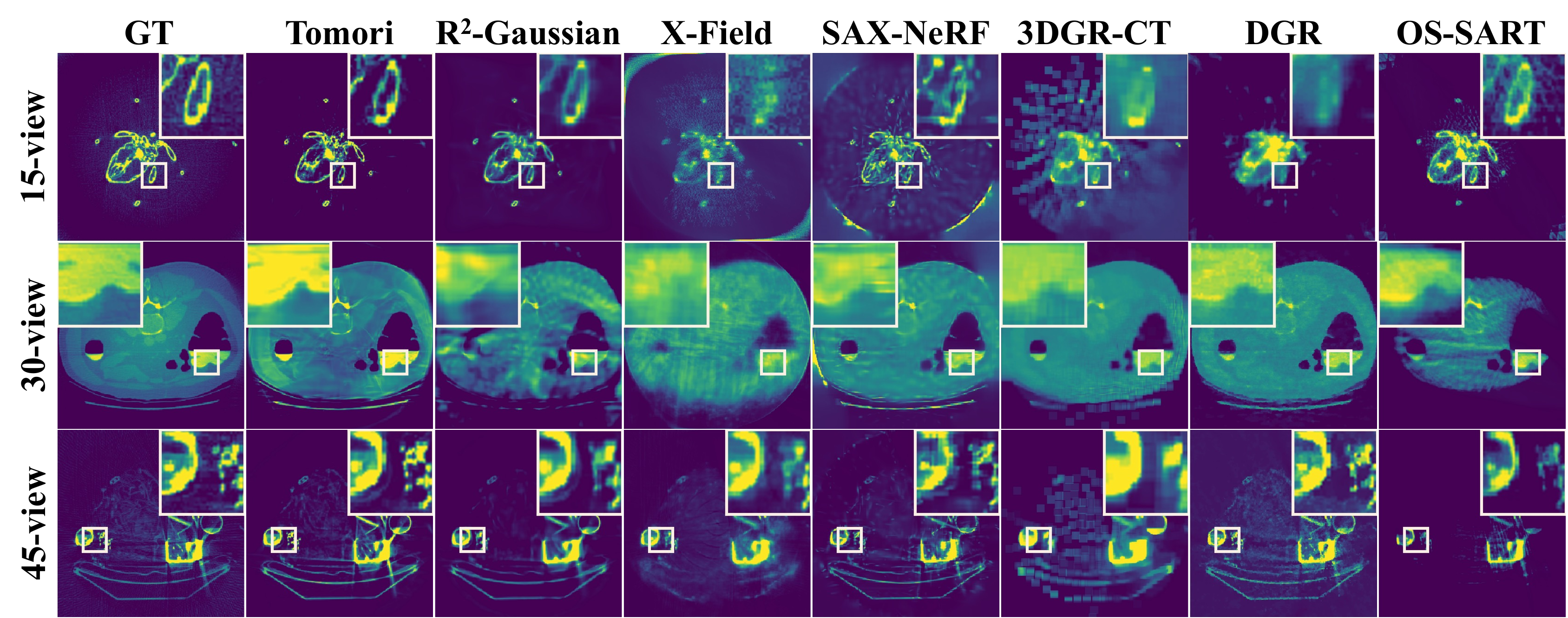}
    \caption{\textbf{Tomographic reconstruction results on synthetic scenes.} Intensity values are mapped to color for better visualization.}
    \label{fig:results}
\end{figure*}

\begin{table}[!t]
    \centering
    \Huge
    \setlength{\tabcolsep}{1mm}
    \caption{\textbf{Evaluations on novel projection synthesis on captured scenes.}}
    \label{tab:real}
    \resizebox{0.9\linewidth}{!}{
    \begin{tabular}{l ccc ccc ccc}
    \toprule
    View count  & \multicolumn{3}{c}{15} & \multicolumn{3}{c}{30} & \multicolumn{3}{c}{45}  \\
    \cmidrule(lr){2-4}\cmidrule(lr){5-7}\cmidrule(lr){8-10}
    Metric & Ps$^\uparrow$ & Sm$^\uparrow$ & Lp$^\downarrow$  & Ps$^\uparrow$ & Sm$^\uparrow$ & Lp$^\downarrow$ & Ps$^\uparrow$ & Sm$^\uparrow$ & Lp$^\downarrow$   \\\cmidrule(lr){1-10}

    OS-SART&11.0&0.46&0.67&19.9&0.61&0.43&23.5&0.77&0.39 \\
    SAX-NeRF&18.4&0.60&0.48&26.0&0.93&0.28&30.4&0.93&0.21\\
    R$^2$-Gaussian&22.0&0.80&0.33&26.1&0.95&0.24&30.9&0.96&0.19\\
    3DGR-CT&14.9&0.61&0.48&22.4&0.84&0.33&29.1&0.91&0.19 \\
    X-Field&12.5&0.43&0.67&20.0&0.75&0.39&27.0&0.84&0.29 \\
    DGR&18.9&0.70&0.44&20.4&0.78&0.34&27.4&0.86&0.22 \\
    \methodName&\textbf{26.7**}&\textbf{0.88*}&\textbf{0.30*}&\textbf{29.0*}&\textbf{0.96*}&\textbf{0.24}&\textbf{33.6*}&\textbf{0.98*}&\textbf{0.15*} \\
    \bottomrule
    \end{tabular}}
    
\end{table}

\begin{table}[ht]
    \centering
    \Huge
    \caption{\textbf{Ablation study.} Metrics are evaluated on tomographic reconstruction results from synthetic scenes.}
    \setlength{\tabcolsep}{1.5mm}
    \label{tab:ab}
    \resizebox{0.9\linewidth}{!}{
    \begin{tabular}{l ccc ccc ccc}
    \toprule
         \multirow{1}{*}[-2ex]{Variant}   & \multicolumn{3}{c}{15 views} & \multicolumn{3}{c}{30 views}& \multicolumn{3}{c}{45 views}\\
         \cmidrule(lr){2-4}\cmidrule(lr){5-7}\cmidrule(lr){8-10}
          & Ps$^\uparrow$ & Sm$^\uparrow$ & Lp$^\downarrow$  & Ps$^\uparrow$ & Sm$^\uparrow$ & Lp$^\downarrow$& Ps$^\uparrow$ & Sm$^\uparrow$ & Lp$^\downarrow$ \\\cmidrule(lr){1-10}
        Without $\mathcal{L}_{\rm s}$&24.1&0.60&0.49&27.5&0.76&0.29&33.3&0.93&0.16\\
        Without $\mathcal{L}_{\rm p}$&23.5&0.53&0.47&26.9&0.71&0.30&33.1&0.93&0.18\\
       Without $\mathcal{L}_{\rm s}$, $\mathcal{L}_{\rm p}$&22.0&0.50&0.49&25.6&0.68&0.33&32.0&0.90&0.21\\
        Fixed levels&24.4&0.65&0.44&28.1&0.79&0.28&33.1&0.93&0.16\\
        Isolated control&22.7&0.58&0.46&26.9&0.73&0.31&32.4&0.90&0.20\\
       Refinement only&22.3&0.54&0.49&25.6&0.68&0.32&32.2&0.91&0.21\\
       \methodName&\textbf{25.5}&\textbf{0.66}&\textbf{0.44}&\textbf{29.9}&\textbf{0.80}&\textbf{0.25}&\textbf{36.0}&\textbf{0.96}&\textbf{0.12}\\
    \bottomrule
    \end{tabular}}
\end{table}
\section{Experiments}

We evaluate \methodName on sparse-view tomographic reconstruction and held-out novel projection synthesis using PSNR (Ps), SSIM~\cite{wang2004image} (Sm), and LPIPS~\cite{zhang2018unreasonable} (Lp). Metrics are computed between reconstructed and reference axial slices, and between synthesized and held-out projections. We compare against OS-SART~\cite{wang2004ordered} and five state-of-the-art optimization-based tomography methods: SAX-NeRF~\cite{cai2024structure}, R$^2$-Gaussian~\cite{zha2024r}, 3DGR-CT~\cite{li20253dgr}, X-Field~\cite{wang2025xfield}, and DGR~\cite{wu2025discretized}. In Table~\ref{tab:syn1} and Table~\ref{tab:real}, superscripts ``*'' and ``**'' indicate statistically significant gains over the second-best method at $p<0.05$ and $p<0.01$, respectively. More details can be found in the online repository.

\subsection{Evaluation on Synthetic Scenes}
We assemble 50 objects from the public X3D~\cite{cai2024structure}, Flowers~\cite{ijiri2014flower}, OVert~\cite{blackburn2024increasing}, and CT-RATE~\cite{hamamci2024developing} datasets, covering gadgets, plants, fossils, cultural artifacts, and human anatomy. As shown in Table~\ref{tab:syn1}, \methodName achieves the best or tied-best reconstruction and novel-view synthesis performance across all tested view counts. The gain is largest at the lowest view count, indicating that coarse-to-fine constraints help stabilize primitive localization under sparse angular sampling. Qualitatively, Figure~\ref{fig:results} shows that \methodName reduces radial streaks and boundary drift while preserving fine structures in challenging regions.

\subsection{Evaluation on Captured Scenes}
To validate practical utility, we further evaluate on 19 captured scenes: 8 everyday objects and 11 biological insect specimens acquired under cone-beam geometry. These data include sensor noise, heat-induced calibration errors, and fine internal structures. Full-angle FDK reconstructions~\cite{feldkamp1984practical} serve as approximate references for visual assessment in the online repository, while quantitative evaluation is averaged over held-out projections.
 
As reported in Table~\ref{tab:real}, \methodName consistently outperforms all baselines in novel projection synthesis across all tested view counts. These results indicate that the proposed geometric scaffold remains effective under realistic acquisition imperfections that often destabilize unconstrained primitive optimization.

\subsection{Ablations}
We first ablate the cross-level alignment loss $\mathcal{L}_{\rm s}$ and the projection-space regularization loss $\mathcal{L}_{\rm p}$. As shown in Table~\ref{tab:ab}, removing either loss degrades performance and removing both causes the largest drop, supporting that coarse-to-fine levels require explicit cross-level geometric coupling. $\mathcal{L}_{\rm p}$ contributes more strongly by confining child primitives to the projected support of their parents, while $\mathcal{L}_{\rm s}$ further improves consistency by aligning mass and covariance across levels.
 
To isolate the benefit of our structure-preserving capacity adaptation, we compare three variants: \emph{fixed levels}, which disables adaptive control after initializing each parent with four child primitives; \emph{isolated control}, which, similar to concurrent level-of-detail coarse-to-fine modelings~\cite{kerbl2024hierarchical}, constrains children geometrically without preserving parent-child structure; and \emph{refinement only}, which keeps a single flat collection of Gaussians and refines it by gradually unlocking higher frequencies. As shown in Table~\ref{tab:ab}, \emph{fixed levels} already performs competitively, showing that coarse-to-fine organization is a useful tomographic prior. Structure-preserving capacity adaptation further improves performance by adding capacity to under-reconstructed regions while maintaining parent-child consistency. In contrast, \emph{isolated control} breaks parent-child consistency and degrades toward unconstrained optimization, as does \emph{refinement only}, which supports that, without occlusion to localize supervision, direct frequency refinement as in~\cite{yang2023freenerf} does not transfer to CT.
\section{Conclusion}
We introduce \methodName, a coarse-to-fine Gaussian representation that counters the representation ambiguity of sparse-view CT by anchoring fine primitives to coarser structures more reliably constrained by sparse projections. Via cross-level alignment, projection-space regularization, and structure-preserving capacity adaptation, it suppresses implausible primitives while preserving detail, improving reconstruction quality and reducing artifacts on both synthetic and captured scenes.
\textbf{Limitations.} Our coarse-to-fine levels rely on predefined frequency cutoffs; though simple and stable, these may be suboptimal under nonuniform frequency content thus could instead be selected adaptively from the measurements. Reconstruction also remains difficult under extreme sparsities, limited angular coverage or severely miscalibrated acquisitions, where fine-scale structures stay weakly constrained. Further discussions and failure analysis are available in the online repository.
\section*{Acknowledgements}
This paper is supported by JST-Mirai programs (JPMJMI23G1, JPMJMI24G1), the Royal Society ISPF International Collaboration Award (ICA\textbackslash R2\textbackslash 252130), as well as UTokyo-Google AI Symbiotic Future Society Program.

\newpage\appendix
\setcounter{figure}{6}
\setcounter{table}{4}
\section*{Supplementaries}

This supplementary document provides additional technical details and experimental results that complement the main paper. Section~\ref{sec:derivation}provides additional derivation details for the tomographic Gaussian rendering and voxelization process in Equations~2–3. Section~\ref{sec:dataset} describes the datasets, implementation details, and data preprocessing pipeline. Section~\ref{sec:parameter} analyzes the sensitivity of \methodName to the choice of filtered targets $p^l$ and the number of levels $L$. Section~\ref{sec:analysis}presents a computational complexity analysis and compares \methodName with representative data-driven reconstruction methods. Section~\ref{sec:visuals} provides additional qualitative and quantitative results for both synthetic and real captured datasets, complementing Figure~5 and Tables~1–2 in the main paper. Finally, Section~\ref{sec:fail} discusses the limitations of \methodName through representative failure cases, including extremely sparse-view settings, insufficient angular coverage, scanner noise and  miscalibration.

\section{Tomographic Gaussians}
\label{sec:derivation}
This section provides the full derivation of the closed-form projection and the recovered attenuation field for the tomographic Gaussians introduced in Equations~2--3 of the main text. We first derive the line integral of a single primitive along an arbitrary ray, and then describe how the volumetric attenuation field is evaluated after optimization.

\subsection{Closed-form Ray Integral}

Recall that each primitive is a scaled Gaussian
\begin{equation}
    G_i(\mathbf{x}) = \rho_i \exp\left(
        -\tfrac{1}{2}(\mathbf{x} - \boldsymbol{\mu}_i)^\top
        \boldsymbol{\Sigma}_i^{-1}
        (\mathbf{x} - \boldsymbol{\mu}_i)
    \right),
\end{equation}
with density $\rho_i \in \mathbb{R}$, mean $\boldsymbol{\mu}_i \in \mathbb{R}^3$, and covariance $\boldsymbol{\Sigma}_i \in \mathbb{S}_{++}^{3}$. A detector pixel $(u,v)$ records the line integral of all primitives along the camera ray $\mathbf{r}(t) = \mathbf{o} + t\mathbf{d}$, with origin $\mathbf{o}$ and unit direction $\mathbf{d}$:
\begin{equation}
\label{eq:appendix_proj}
    p(u,v) = \sum_i \int_{-\infty}^{\infty} G_i(\mathbf{o} + t\mathbf{d})\,\mathrm{d}t.
\end{equation}
Here the sum runs over the primitives of a single level, so that $p(\mathcal{G}^l)$ in Equation~11 of the main text is rendered from $\mathcal{G}^l$ alone; levels are never composited together.
Since the primitives are integrated independently, it suffices to evaluate the integral for a single $G_i$. Substituting the ray into the exponent and defining the offset $\boldsymbol{\Delta}_i = \mathbf{o} - \boldsymbol{\mu}_i$, the argument becomes
\begin{equation}
    \mathbf{r}(t) - \boldsymbol{\mu}_i = \boldsymbol{\Delta}_i + t\mathbf{d},
\end{equation}
so the quadratic form expands as
\begin{equation}
\begin{split}
    (\mathbf{r}(t)-\boldsymbol{\mu}_i)^\top \boldsymbol{\Sigma}_i^{-1} (\mathbf{r}(t)-\boldsymbol{\mu}_i)
    &= (\boldsymbol{\Delta}_i + t\mathbf{d})^\top \boldsymbol{\Sigma}_i^{-1} (\boldsymbol{\Delta}_i + t\mathbf{d}) \\
    &= A_i t^2 + 2 B_i t + C_i,
\end{split}
\end{equation}
where the scalar coefficients are
\begin{equation}
\label{eq:appendix_coeffs}
    A_i = \mathbf{d}^\top \boldsymbol{\Sigma}_i^{-1} \mathbf{d}, \quad
    B_i = \mathbf{d}^\top \boldsymbol{\Sigma}_i^{-1} \boldsymbol{\Delta}_i, \quad
    C_i = \boldsymbol{\Delta}_i^\top \boldsymbol{\Sigma}_i^{-1} \boldsymbol{\Delta}_i.
\end{equation}
Because $\boldsymbol{\Sigma}_i^{-1} \in \mathbb{S}_{++}^{3}$ and $\mathbf{d}$ is a nonzero unit vector, we have $A_i = \mathbf{d}^\top \boldsymbol{\Sigma}_i^{-1} \mathbf{d} > 0$, so the integrand is a well-defined one-dimensional Gaussian in $t$. The single-primitive integral is therefore
\begin{equation}
    \int_{-\infty}^{\infty} \rho_i \exp\!\left(-\tfrac{1}{2}\left(A_i t^2 + 2 B_i t + C_i\right)\right) \mathrm{d}t.
\end{equation}
Completing the square in $t$,
\begin{equation}
    A_i t^2 + 2 B_i t + C_i
    = A_i\!\left(t + \frac{B_i}{A_i}\right)^{\!2} + \left(C_i - \frac{B_i^2}{A_i}\right),
\end{equation}
and applying the Gaussian identity $\int_{-\infty}^{\infty} \exp(-\tfrac{1}{2}A_i s^2)\,\mathrm{d}s = \sqrt{2\pi / A_i}$ with the shift $s = t + B_i/A_i$, the term independent of $t$ factors out of the integral, yielding the closed form
\begin{equation}
\label{eq:appendix_render}
    p(u,v) = \sum_i \rho_i \sqrt{\frac{2\pi}{A_i}}\,
        \exp\!\left(-\tfrac{1}{2}\left(C_i - \frac{B_i^2}{A_i}\right)\right).
\end{equation}
Equation~\eqref{eq:appendix_render} is fully differentiable with respect to $\rho_i$, $\boldsymbol{\mu}_i$, and $\boldsymbol{\Sigma}_i$, allowing gradients from the projection loss to propagate to all primitive parameters.

\subsection{Attenuation Field Recovery}

After optimization, the continuous attenuation field is obtained by evaluating the sum of all primitives directly in 3D, without ray integration. For any query point $\mathbf{x} \in \mathbb{R}^3$,
\begin{equation}
\label{eq:appendix_field}
    f(\mathbf{x}) = \sum_i \rho_i \exp\!\left(
        -\tfrac{1}{2}(\mathbf{x} - \boldsymbol{\mu}_i)^\top
        \boldsymbol{\Sigma}_i^{-1}
        (\mathbf{x} - \boldsymbol{\mu}_i)
    \right).
\end{equation}
The sum runs over the finest level $\mathcal{G}^{L-1}$, which is the reconstruction we report; the coarser levels act purely as optimization-time geometric constraints and are discarded at inference, so voxelization cost is identical to a single-level method.
Following~\cite{zha2024r}, the discrete reconstruction is recovered by evaluating $f$ on a predefined voxel grid $\{\mathbf{x}_v\}$, i.e., $f_v = f(\mathbf{x}_v)$, with CUDA acceleration. 

\subsection{Geometry-constrained Refinement}
\paragraph{Cross-level Alignment.} Equation~5 of the main text pools a child group into a single Gaussian $\mathcal{M}(\mathcal{C}^l_i)=G(\tilde\rho,\tilde{\boldsymbol\mu},\tilde{\boldsymbol\Sigma})$. We match the aggregated mass, position and covariance toward its parent at a coarser level $l-1$. Because our primitives carry an independent amplitude $\rho$ rather than being normalized densities, we hereby derive precisely which quantities this pooling preserves.

The pooled mean and covariance are exact mass-weighted moments of the child group: with $w_j\propto\rho_j|\boldsymbol\Sigma_j|^{1/2}$, i.e.\ the integrated mass of child $j$ up to a common $(2\pi)^{3/2}$ factor, $\tilde{\boldsymbol\mu}$ and $\tilde{\boldsymbol\Sigma}$ are the first and second central moments of the group. The pooled amplitude is instead defined as a convex combination $\tilde\rho=\sum_j w_j\rho_j$, which matches the \emph{amplitude scale} of the group rather than its total integral: since $\tilde{\boldsymbol\Sigma}$ additionally absorbs the spatial spread term $\sum_j w_j(\boldsymbol\mu_j-\tilde{\boldsymbol\mu})(\boldsymbol\mu_j-\tilde{\boldsymbol\mu})^\top$, in general $\tilde\rho|\tilde{\boldsymbol\Sigma}|^{1/2}\ge\sum_j\rho_j|\boldsymbol\Sigma_j|^{1/2}$, with equality if and only if all children are co-located. 


\paragraph{Projection-space regularization.}
Given that each Gaussian has infinite support, the regularization constraint is defined on its $\epsilon$-support ellipsoid $e(G;\epsilon)$ (Equation~8), which the axis-aligned box $\mathcal{B}(G;\epsilon)$ (Equation~9) bounds conservatively from the outside, $e(G;\epsilon)\subseteq\mathcal{B}(G;\epsilon)$. Substituting the box for the ellipsoid therefore makes the containment test stricter: since a child's box contains its true support, $m\to1$ (the child-box projection lying inside the parent's) already guarantees that the child's actual support is contained, whereas a genuinely contained child may still register $m<1$ when its bounding box overhangs. Containment under $m\to1$ is thus \emph{sufficient but not necessary}; the relaxation is one-sided, so that it can over-constrain but never under-constrain, ensuring the penalty $1-m$ always points in the correct direction.

\section{Experiment Details}
\label{sec:dataset}

\paragraph{Scanner geometries.}
We summarize the scanner geometries for all synthetic and captured datasets in Table~\ref{tab:scanner}. The evaluation covers parallel-, fan-, and cone-beam settings, as well as a range of detector resolutions, volume sizes, and source-object distances. These configurations provide a broad testbed for evaluating the robustness of \methodName across different acquisition setups.

\begin{table*}[ht]
    \centering
    \caption{
    \textbf{Scanner geometries for synthetic and captured scenes.}
    DSD and DSO denote the source-to-detector distance and source-to-object-origin distance, respectively. ``Bio.'' and ``Obj.'' refer to the biological insect specimens and plastic/resin objects used in the captured-scene evaluation.
    }
    \label{tab:scanner}\Huge
    \resizebox{\linewidth}{!}{
    \begin{tabular}{lcc c cc cc cc}
    \toprule
         \multirow{2}{*}{Dataset}&Is& Scanner &\multirow{2}{*}{Scene}&Detector&Volume&Detector pixel &Volume voxel&\multirow{2}{*}{DSD(mm)}&\multirow{2}{*}{DSO(mm)}\\
&synthetic?&geometry&&size(mm$^2$)&size(mm$^3$)&count&count\\\midrule
\multirow{15}{*}{X3D}&\multirow{15}{*}{Yes}&\multirow{15}{*}{Cone-beam}&Carp&768$\times$768&512$\times$200$\times$100&768$\times$768&512$\times$256$\times$256&1500&1000\\
&&&Chest&256$\times$256&128$\times$128$\times$128&256$\times$256&128$\times$128$\times$128&1500&1000\\
&&&Engine&512$\times$512&128$\times$256$\times$256&512$\times$512&128$\times$256$\times$256&1500&1000\\
&&&Foot&512$\times$512&256$\times$256$\times$256&512$\times$512&256$\times$256$\times$256&1500&1000\\
&&&Head&512$\times$512&201$\times$258$\times$254&512$\times$512&128$\times$256$\times$256&1500&1000\\
 &&&Jaw&512$\times$512&256$\times$256$\times$256&512$\times$512&256$\times$256$\times$256&1500&1000\\
&&&Leg&512$\times$512&372$\times$341$\times$341&512$\times$512&93$\times$341$\times$341&1500&1000\\
&&&Pancreas&1024$\times$1024&278$\times$512$\times$512&1024$\times$1024&240$\times$512$\times$512&1500&1000\\
&&&Pelvis&1024$\times$1024&556$\times$429$\times$429&1024$\times$1024&174$\times$512$\times$512&1500&1000\\
&&&Teapot&512$\times$512&178$\times$256$\times$256&512$\times$512&178$\times$256$\times$256&1500&1000\\
&&&Abdomen&1024$\times$1024&463$\times$320$\times$320&1024$\times$1024&463$\times$512$\times$512&1500&1000\\
&&&Aneurism&512$\times$512&256$\times$256$\times$256&512$\times$512&256$\times$256$\times$256&1500&1000\\
&&&Backpack&1024$\times$1024&466$\times$500$\times$500&1024$\times$1024&373$\times$512$\times$512&1500&1000\\
        &&&Bonsai&512$\times$512&256$\times$256$\times$256&512$\times$512&256$\times$256$\times$256&1500&1000\\
&&&Box&1024$\times$1024&442$\times$492$\times$492&1024$\times$1024&442$\times$492$\times$492&1500&1000\\
Flowers&Yes&Fan-beam&All (9)&25.6$\times$25.6&51.2$\times$25.6$\times$25.6&512$\times$256&256$\times$256$\times$256&150&100\\
OVert&Yes&Parallel-beam&All (16)&256$\times$256&256$\times$256$\times$256&256$\times$256&256$\times$256$\times$256&950&500\\
CT-RATE&Yes&Parallel-beam&All (10)&256$\times$256&256$\times$256$\times$256&256$\times$256&256$\times$256$\times$256&950&500\\\midrule
         \multirow{11}{*}{Bio.}&\multirow{11}{*}{No}&\multirow{11}{*}{Cone-beam}&E00&49.97$\times$99.94&21$\times$46$\times$46&1024$\times$2048&512$\times$1088$\times$1088&390.00&169.63\\
&&&E01&49.97$\times$99.94&27$\times$57$\times$57&1024$\times$2048&512$\times$1088$\times$1088&390.00&212.72\\
&&&E02&49.97$\times$99.94&22$\times$49$\times$49&1024$\times$2048&512$\times$1120$\times$1120&390.00&177.21\\
&&&E03&49.97$\times$99.94&30$\times$64$\times$64&1024$\times$2048&512$\times$1088$\times$1088&390.00&236.59\\
&&&E04&49.97$\times$99.94&23$\times$47$\times$47&1024$\times$2048&512$\times$1024$\times$1024&390.00&186.03\\
&&&E05&49.97$\times$99.94&30$\times$64$\times$64&1024$\times$2048&512$\times$1088$\times$1088&390.00&236.59\\
&&&E06&49.97$\times$99.94&21$\times$46$\times$46&1024$\times$2048&512$\times$1088$\times$1088&390.00&170.17\\
&&&E07&49.97$\times$99.94&19$\times$43$\times$43&1024$\times$2048&512$\times$1120$\times$1120&390.00&154.96\\
&&&E08&49.97$\times$99.94&23$\times$47$\times$47&1024$\times$2048&512$\times$1024$\times$1024&390.00&186.03\\
&&&E09&49.97$\times$99.94&23$\times$47$\times$47&1024$\times$2048&512$\times$1024$\times$1024&390.00&186.03\\
&&&E10&49.97$\times$99.94&27$\times$57$\times$57&1024$\times$2048&512$\times$1088$\times$1088&390.00&212.72\\\midrule
    \multirow{8}{*}{Obj.}&\multirow{8}{*}{No}&\multirow{8}{*}{Cone-beam}&T00&145.73$\times$116.42&83.84$\times$107.31$\times$107.31&736$\times$588&200$\times$512$\times$512&431.8&330\\
    &&&T01&145.73$\times$116.42&83.84$\times$107.31$\times$107.31&736$\times$588&200$\times$512$\times$512&431.8&330\\
    &&&T02&145.73$\times$116.42&83.84$\times$107.31$\times$107.31&736$\times$588&200$\times$512$\times$512&431.8&330\\
    &&&T03&145.73$\times$116.42&83.84$\times$107.31$\times$107.31&736$\times$588&200$\times$512$\times$512&431.8&330\\
    &&&T04&145.73$\times$116.42&83.84$\times$107.31$\times$107.31&736$\times$588&200$\times$512$\times$512&431.8&330\\
    &&&T05&145.73$\times$116.42&83.84$\times$107.31$\times$107.31&736$\times$588&200$\times$512$\times$512&431.8&330\\
    &&&T06&145.73$\times$116.42&83.84$\times$107.31$\times$107.31&736$\times$588&200$\times$512$\times$512&431.8&330\\
    &&&T07&145.73$\times$116.42&83.84$\times$107.31$\times$107.31&736$\times$588&200$\times$512$\times$512&431.8&330\\
    \bottomrule
    \end{tabular}}
    
\end{table*}

\paragraph{Projection synthesis.}
For the X3D~\cite{cai2024structure}, Flowers~\cite{ijiri2014flower}, OVert~\cite{blackburn2024increasing}, and CT-RATE~\cite{hamamci2024developing} datasets, we use the scanner geometries summarized in Table~\ref{tab:scanner}. For each scene, we generate 360 densely sampled projections with LEAP~\cite{kim2023differentiable} over a full angular range. To better approximate real scanner measurements, we use TIGRE~\cite{biguri2016tigre} to inject Gaussian and Poisson noise ($\sigma=5$, $\lambda=2\times10^5$) into the simulated projections to simulate a 10\% dosage setting. Sparse-view inputs are then selected at uniform angular intervals to maintain broad angular coverage, and the remaining projections are held out for novel-view synthesis evaluation.

\paragraph{Implementation details.}
\methodName is implemented in PyTorch~\cite{paszke2019pytorch} with CUDA acceleration. We adopt the learning-rate schedule and population-control hyperparameters of R$^2$-Gaussian~\cite{zha2024r}, and list the remaining hyperparameters of \methodName in Table~\ref{tab:hyper}. All projections are normalized to $[0,1]$ before optimization for numerical stability. We report PSNR, SSIM~\cite{wang2004image}, and LPIPS~\cite{zhang2018unreasonable}, computed on axial slices for reconstruction and on 2D projections for novel-view synthesis, and averaged over all slices or over all held-out projections, respectively. For each method, prior to metric computation, each reconstructed slice or synthesized projection is clipped to its 5th-95th percentile range to suppress outliers and then normalized to $[0,1]$. All other baselines use their official public implementations with the authors' default hyperparameters, the same random initialization protocol, and the iteration budgets listed in Table~\ref{tab:runtime}. 

\begin{table}[h]
    \centering
    \caption{
    \textbf{Hyperparameter settings for \methodName.}
    Gaussian primitives are randomly initialized. We avoid initialization from FDK~\cite{feldkamp1984practical} or other iterative reconstructions, as doing so may propagate their sparse-view reconstruction errors into \methodName.
    }
    \label{tab:hyper}\resizebox{\linewidth}{!}{
    \begin{tabular}{lc}
    \toprule
     Parameter & Value \\
     \midrule
     Learning rate for position $\boldsymbol{\mu}$ & $2\times10^{-4}\rightarrow2\times10^{-5}$ \\
     Learning rate for density $\rho$ & $1\times10^{-2}\rightarrow1\times10^{-3}$ \\
     Learning rate for scaling $\mathbf{s}$ & $5\times10^{-3}\rightarrow5\times10^{-4}$ \\
     Learning rate for rotation $\mathbf{r}$ & $1\times10^{-3}\rightarrow1\times10^{-4}$ \\
     Pruning threshold $\epsilon$&$1\times10^{-3}$\\
     Densification gradient threshold & $5\times10^{-5}$\\
     Number of probes for $\mathcal{L}_{\rm p}$ per iteration & 2\\
     Initial Gaussian count per level $|\mathcal{G}^l|$ & $2000$ \\
     Cross-level alignment weight $\lambda_{1}$ & $1$ \\
     Projection-space regularization weight $\lambda_{2}$ & $0.1$ \\
     Number of hierarchy levels $L$ & $5$ \\
     \bottomrule
    \end{tabular}}
\end{table}

\section{Parameter Sensitivity}
\label{sec:parameter}
We evaluate sensitivity to the band-limited targets $p^l$ and the number of hierarchy levels $L$.
\paragraph{Filtered targets and base frequency.}
Table~\ref{tab:pl} varies the multiplier $\alpha$ that uniformly scales our Nyquist-derived cutoff schedule $\alpha\omega_0\frac{L-1}{L-1-l}$, controlling how aggressively the coarse and intermediate scales are low-pass filtered ($l=L-1$ stays unfiltered for any $\alpha$). The collapse at $\alpha=10$ is exactly the predicted failure mode: the coarse cutoff approaches the full bandwidth and the anchors begin fitting high-frequency aliasing. The Nyquist-derived $\omega_0$ is thus a safe upper bound on the anchor bandwidth, not a tuned optimum---within that bound the exact cutoff matters little, since the hierarchy only requires anchors to stay inside the measurement-supported band. We report all main-paper results at the theory-derived $\alpha=1$ rather than the slightly better $\alpha=2$, so as not to tune the cutoff on the evaluation set; adaptive cutoff selection from the measurements is left to future work. Augmenting the targets with an OS-SART reprojection module $\mathrm{ReProject}(p)$ helps marginally near the default ($+0.2$\,dB at $\alpha=1$) but not elsewhere, as reprojection introduces its own errors under sparse views, indicating our supervision is already well-conditioned without reprojection-consistency constraints.
\paragraph{Number of geometric scales.}
Table~\ref{tab:L} studies the number of scales $L$. A single scale is insufficient ($25.6$\,dB): the coarse-to-fine structure degenerates into a flat collection of primitives under the fidelity constraint alone, despite matching the finest-level capacity. This mirrors the \emph{refinement-only} setup in Table~3, where feeding the same flat collection projections of gradually increasing cutoff yields comparable performance. Adding scales improves reconstruction substantially at first, peaking at $29.9$\,dB at our default $L=5$.
Beyond the peak, quality declines gradually: too few scales cannot capture the coarse-to-fine structure, while too many spread a fixed optimization budget too thinly to resolve fine detail. The design stays lightweight, with peak VRAM growing slowly in $L$. Optimization time grows with $L$, since the geometry-preserving losses and structure-preserving capacity adaptation add overhead scaling with the number of primitives and children per parent, and the hierarchy can destabilize with too many children.

\begin{table}[t]
    \centering
    \caption{\textbf{Sensitivity of \methodName towards differently filtered targets.} We ablate on the choice of $p^l$ with or without the inclusion of an additional OS-SART-based reprojection module $\text{ReProject}(\cdot)$, as well as the choice of base frequency with an multiplier $\alpha$ on the Nyquist-derived frequency base $\omega_0=\frac{M}{\pi}$ used in the main paper ($\alpha=1$). We report PSNR values for 30-view reconstruction on synthetic datasets.}
    \resizebox{0.9\linewidth}{!}{
    \begin{tabular}{c ccccc}
    \toprule
    $p^l$ & $\alpha=0.1$ & $0.5$ & $1$ & $2$ & $10$ \\
    \midrule
    \multicolumn{6}{c}{$p=\mathcal{F}\!\left(p^*,\,\alpha\omega_0\frac{L-1}{L-1-l}\right)$}  \\\addlinespace
    \multicolumn{1}{l}{$p$} & 29.7& 29.8&29.9 & 30.3& 28.9\\
    \multicolumn{1}{l}{$\mathrm{ReProject}(p)$} &29.6& 29.9& 30.1& 30.0& 28.2 \\
    \bottomrule
    \end{tabular}}
    \label{tab:pl}
\end{table}

\begin{table}[t]
    \centering
    \caption{\textbf{Sensitivity of \methodName towards the number of geometrical scales.} We compare the performance of 30-view reconstruction on synthetic datasets, as well as its peak VRAM usage and total duration for these optimizations.}
    \resizebox{\linewidth}{!}{
    \begin{tabular}{l cccc}
    \toprule
    Metric & $L=$1 & 2 & 5 (default) & 10 \\
    \midrule
    Reconstruction PSNR (dB) &25.6&27.4&29.9&28.6\\
    Peak VRAM usage (GB) &0.69&1.45&2.02&2.33\\
    Optimization time (s) &1254.97&1806.61&2046.63&4433.09\\
    Primitive count at level $L-1$ & $2.0\times10^5$& $1.8\times10^5$& $1.6\times10^5$& $1.6\times10^5$\\
    \bottomrule
    \end{tabular}}
    \label{tab:L}
\end{table}

\begin{table}[]
    \centering
    \caption{\textbf{Matched-budgets experiments of \methodName and second-best baselines.} We compare the performance of 30-view reconstruction on synthetic datasets of matched reconstruction time and/or Gaussian counts. We only match methods whose reconstruction time is shorter than \methodName, and Gaussian counts are matched to roughly the same amount as \methodName's total Gaussian count by denser initializations.}
    \resizebox{0.9\linewidth}{!}{
    \begin{tabular}{l ccc}
    \toprule
       Method  &  Ps$\uparrow$ & Sm$\uparrow$ & Lp$\downarrow$ \\\midrule
        R$^2$-Gaussian (matched time)&27.7&0.78&0.28\\
        X-Field (matched time)&22.9&0.65&0.30\\
        R$^2$-Gaussian (matched Gaussian count) &27.3&0.78&0.29\\
        X-Field (matched Gaussian count)&22.0&0.58&0.43\\
        DGR (matched Gaussian count)&29.6&0.78&0.26 \\
        \midrule
        Tomori&29.9&0.80&0.25\\
        \bottomrule
    \end{tabular}}
    \label{tab:matched}
\end{table}

\section{Extended Analysis}
\label{sec:analysis}
 
\paragraph{Runtime analysis.}
Table~\ref{tab:runtime} reports optimization time and memory footprint for \methodName and all baselines under the 30-view setting, averaged over the synthetic scenes. While we initialized only a small number of Gaussians to allow \methodName more freedom to populate the 3D scene, the hierarchy adds overhead relative to single-level Gaussian-splatting baselines, mainly from the cross-level constraints and structure-preserving adaptive control. Even so, \methodName runs roughly twice as fast as NeRF-based and voxel-discretized methods at moderate GPU memory, and matches the best reconstruction quality (29.9\,dB) at about half the optimization time of DGR and under a tenth of its memory. Matching budgets of runtime and Gaussian counts, as shown in Table~\ref{tab:matched}, does not help the second-best baselines with respect to \methodName's superiority.
 
\begin{table}[h]
    \centering
    \caption{
\textbf{Runtime and complexity analysis.}
Per-scene optimization time and peak GPU memory usage under the 30-view reconstruction setting, averaged over the synthetic scenes. For reference, we also list the tomographic reconstruction performance (PSNR) from Table~1. Gaussian-splatting-based methods are optimized for 20{,}000 iterations, while NeRF-based methods are trained for 2{,}000 epochs. OS-SART is a classical iterative reconstruction method and does not involve model optimization or GPU memory tracking in the same sense.
}
    \label{tab:runtime}\resizebox{\linewidth}{!}{
    \begin{tabular}{l c cc}
    \toprule
       \multirow{2}{*}{Method}  & Optimization  & Peak VRAM & Reconstruction   \\
       &time (s)&usage (GB)& performance (dB)\\\midrule
        OS-SART & 24.50 & - & 23.8\\
        SAX-NeRF & 4919.45 & 4.85 &  25.0 \\
        R$^2$-Gaussian & 607.85 & 1.77  & 27.2\\
        3DGR-CT & 4514.01 & 1.57  & 26.8\\
        X-Field & 729.75 & 1.42 & 22.0\\
        DGR & 3988.98 & 22.1 & 29.9\\
        Ours & 2046.63& 2.02 & 29.9\\\bottomrule
    \end{tabular}}
\end{table}
 
\paragraph{Comparison with learning-based methods.}
We compare \methodName with learning-based methods on 50 CT-RATE cases, adding data-driven DiffusionMBIR~\cite{chung2023solving} and DSDF~\cite{pan2025draw} (both pretrained on 5{,}000 CT-RATE cases) to the top data-agnostic baselines from the synthetic benchmark. For each volume we simulate parallel-beam projections under the CT-RATE geometry of Section~\ref{sec:dataset}. As shown in Table~\ref{tab:syn2}, \methodName is the strongest data-agnostic method, ranking first on every metric except 30-view PSNR, where it trails 3DGR-CT by only 0.2\,dB. It also narrows the gap to the pretrained methods, surpassing DiffusionMBIR at 60 views and approaching DSDF despite using no training data. This indicates that conditioning fine-scale refinement on measurement-supported coarse structure yields a strong per-scene geometric prior, without dataset-specific training or any assumed anatomical consistency between training and test distributions.

\begin{table}[ht]
    \centering
    \caption{
\textbf{Tomographic reconstruction results on CT-RATE.}
We compare \methodName with representative data-agnostic optimization methods and learning-based methods pretrained on CT-RATE. Metrics are computed on reconstructed axial slices under 30-view and 60-view parallel-beam acquisition.
}
    \label{tab:syn2}\Huge
    \resizebox{\linewidth}{!}{
    \begin{tabular}{lc ccc ccc}
    \toprule
         \multirow{1}{*}[-2ex]{Method} & \multirow{1}{*}[-0.4ex]{Training}  & \multicolumn{3}{c}{30 views} & \multicolumn{3}{c}{60 views}\\
         \cmidrule(lr){3-5}\cmidrule(lr){6-8}
         & \multirow{1}{*}[0.4ex]{samples} & Ps$^\uparrow$ & Sm$^\uparrow$ & Lp$^\downarrow$  & Ps$^\uparrow$ & Sm$^\uparrow$ & Lp$^\downarrow$ \\\cmidrule(lr){1-8}
        R$^2$-Gaussian~\cite{zha2024r}&0&25.8&0.74&0.28&32.6&0.88&0.21\\
        3DGR-CT~\cite{li20253dgr}&0&29.6&0.77&0.26&33.9&0.86&0.17\\
        DGR~\cite{wu2025discretized}&0&28.4&0.82&0.23&34.0&0.94&0.15\\
        DiffusionMBIR~\cite{chung2023solving}&5000&30.7&0.89&0.22&33.4&0.91&0.18\\
        DSDF~\cite{pan2025draw}&5000&32.1&0.92&0.20&38.9&0.96&0.10\\
        \methodName&0&29.4&0.83&0.22&37.2&0.96&0.11\\
    \bottomrule
    \end{tabular}}
 
\end{table}
 
\paragraph{Pseudo-reconstruction comparisons under captured scenes.}
As ground-truth volumes are unavailable for captured scenes, we take dense-view FDK reconstructions as pseudo ground truth (600 views for biological specimens, 850 for daily objects). As shown in Table~\ref{tab:recon_on_real}, \methodName is best across all metrics and view counts, with the largest margin in the highly sparse 15-view setting (+2.6\,dB over the strongest baseline). This mirrors our synthetic results and confirms that anchoring fine primitives to measurement-supported coarse geometry stays effective under real acquisition noise and calibration imperfections, where unconstrained fine-scale optimization is even more prone to instability.
 
\begin{table}[h]
    \centering
    \setlength{\tabcolsep}{1mm}
    \caption{
    \textbf{Tomographic reconstruction results on captured scenes.}
    Metrics are computed against dense-view FDK reconstructions used as pseudo ground truth (600-view for biological specimens, and 850-view for daily objects).
    }
    \label{tab:recon_on_real}
    \resizebox{\linewidth}{!}{
    \begin{tabular}{l ccc ccc ccc}
    \toprule
    View count & \multicolumn{3}{c}{15} & \multicolumn{3}{c}{30} & \multicolumn{3}{c}{45}  \\
    \cmidrule(lr){2-4}\cmidrule(lr){5-7}\cmidrule(lr){8-10}
    Metric & Ps$^\uparrow$ & Sm$^\uparrow$ & Lp$^\downarrow$  
    & Ps$^\uparrow$ & Sm$^\uparrow$ & Lp$^\downarrow$ 
    & Ps$^\uparrow$ & Sm$^\uparrow$ & Lp$^\downarrow$ \\
    \cmidrule(lr){1-10}
    OS-SART & 17.0 & 0.40 & 0.57 & 25.2 & 0.66 & 0.34 & 29.8 & 0.83 & 0.29 \\
    SAX-NeRF & 19.7 & 0.31 & 0.58 & 28.4 & 0.78 & 0.30 & 32.9 & 0.95 & 0.14 \\
    R$^2$-Gaussian & 20.0 & 0.36 & 0.57 & 29.9 & 0.82 & 0.28 & 34.3 & 0.92 & 0.16 \\
    3DGR-CT& 17.4 & 0.33 & 0.57  & 29.0 & 0.81 & 0.27 & 33.6 & 0.90 & 0.21 \\
    X-Field & 16.2 & 0.25 & 0.66 & 25.5 & 0.66 & 0.32 & 31.6 & 0.81 & 0.24 \\
    DGR & 21.5 & 0.42 & 0.49 & 29.6 & 0.80 & 0.25 & 35.8 & 0.97 & 0.12 \\
    \methodName & \textbf{24.1} & \textbf{0.50} & \textbf{0.46} 
    & \textbf{31.7} & \textbf{0.84} & \textbf{0.25} 
    & \textbf{37.5} & \textbf{0.97} & \textbf{0.09} \\
    \bottomrule
    \end{tabular}}
\end{table}

\section{Qualitative Visualizations}
\label{sec:visuals}
\begin{figure*}[t]
    \centering
    \includegraphics[width=\linewidth]{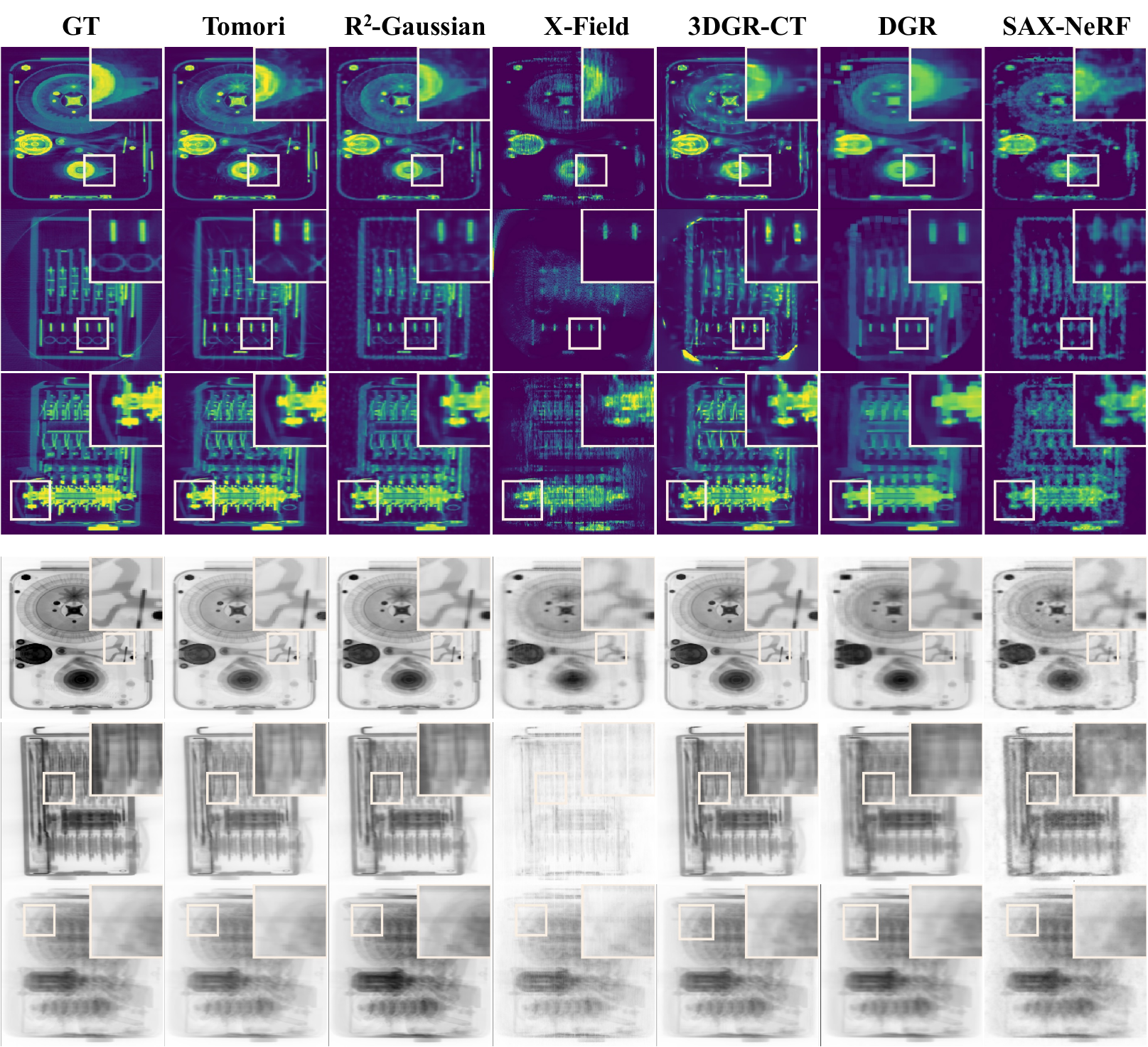}
    \caption{\textbf{Additional qualitative results on synthetic scene from 15-views (slice views).} We show one of its coronal, axial and sagittal slice  as well as three synthesized projections at held-out poses. Intensity values are mapped to a color gradient for visualization.}
    \label{fig:supp0}
\end{figure*}

\begin{figure*}[t]
    \centering
    \includegraphics[width=\linewidth]{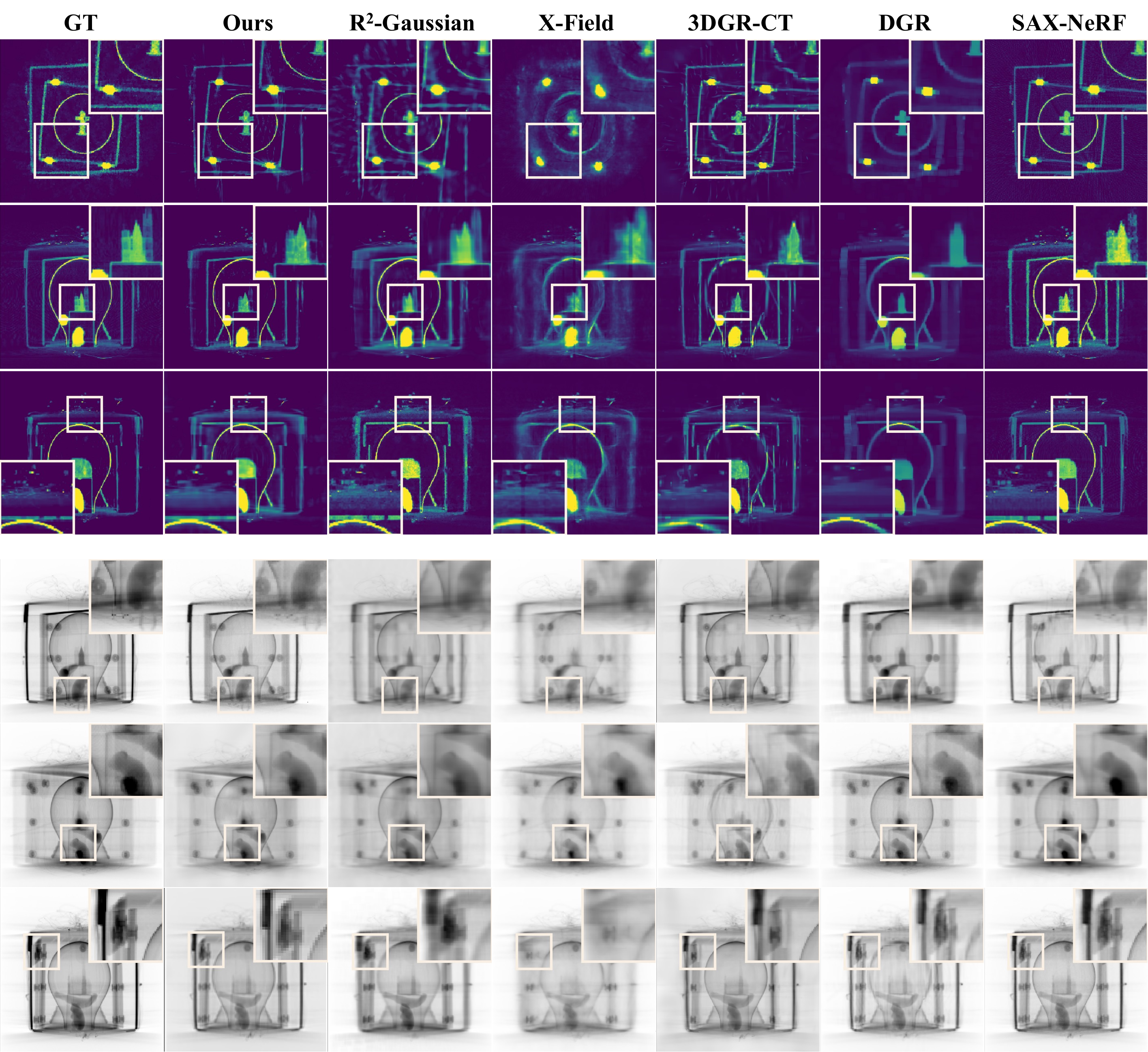}
    \caption{\textbf{Additional qualitative results on synthetic scene from 30-views (slice views).} We show one of its coronal, axial and sagittal slice as well as three synthesized projections at held-out poses. Intensity values are mapped to a color gradient for visualization.}
    \label{fig:supp}
\end{figure*}

\begin{figure*}[t]
    \centering
    \includegraphics[width=\linewidth]{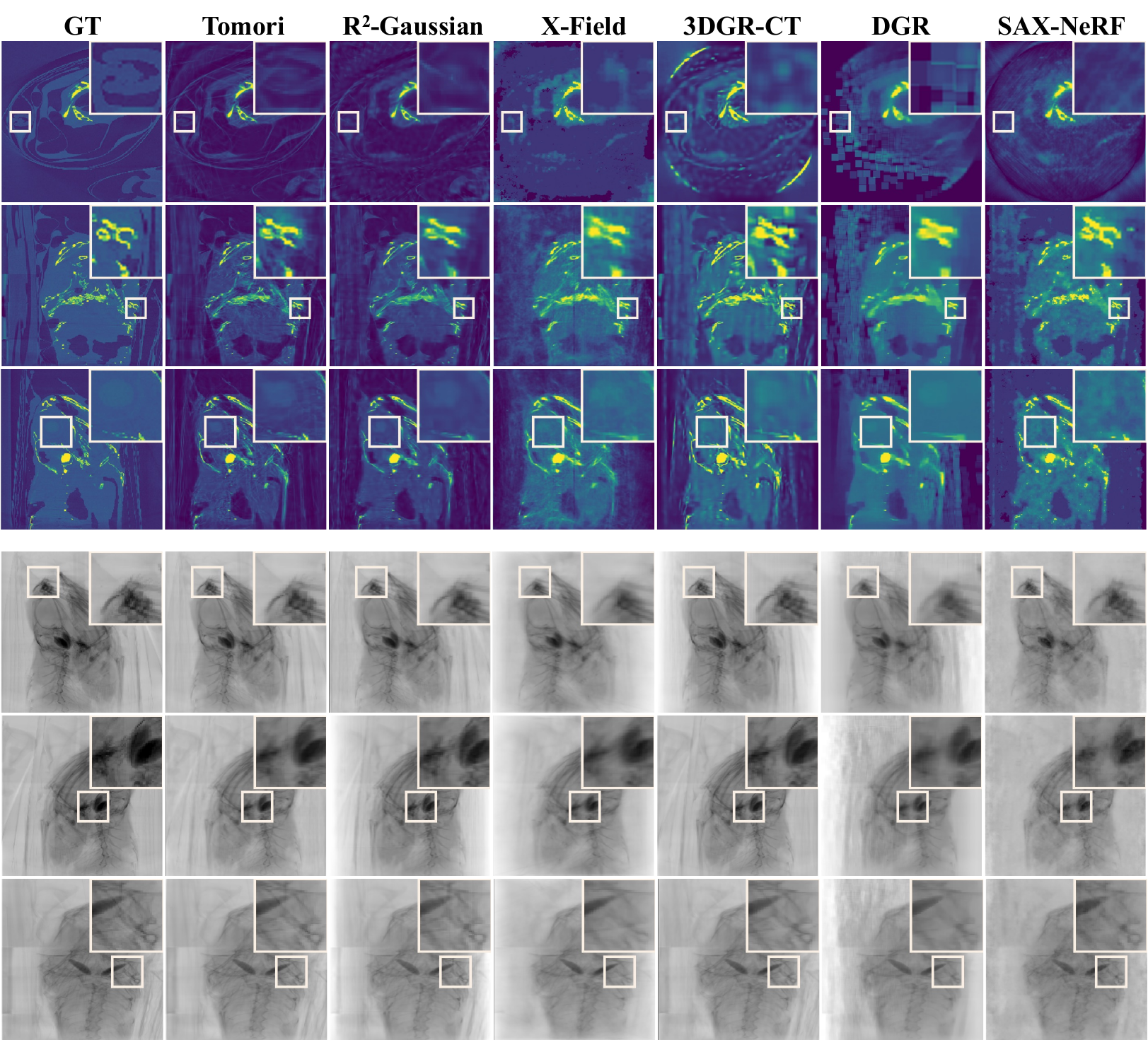}
    \caption{\textbf{Additional qualitative results on synthetic scene from 45-views (slice views).} We show one of its coronal, axial and sagittal slice as well as three synthesized projections at held-out poses. Intensity values are mapped to a color gradient for visualization.}
    \label{fig:suppp}
\end{figure*}

\begin{figure*}[t]
    \centering
    \includegraphics[width=\linewidth]{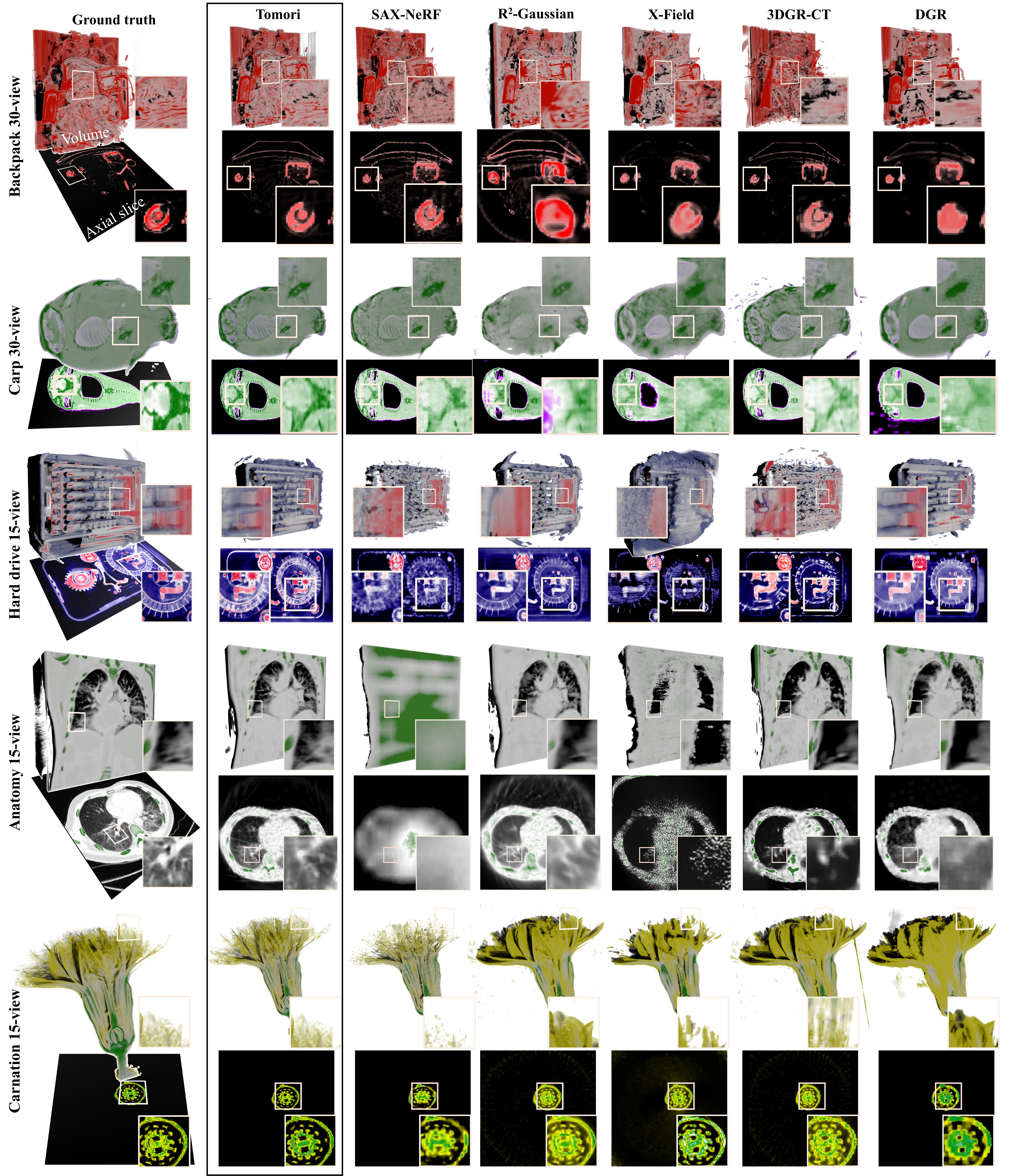}
    \caption{\textbf{Additional qualitative results on synthetic scenes (3D renderings).} For each case, we show one representative sections with zoomed-in regions. These visualizations further demonstrate, from a volumetric perspective, how \methodName's hierarchical modeling suppresses sparse-view artifacts while preserving fine structural details. Intensity values are mapped to different color gradients for visualization.}
    \label{fig:suppl1}
\end{figure*}

\begin{figure*}[t]
    \centering
    \includegraphics[width=1\linewidth]{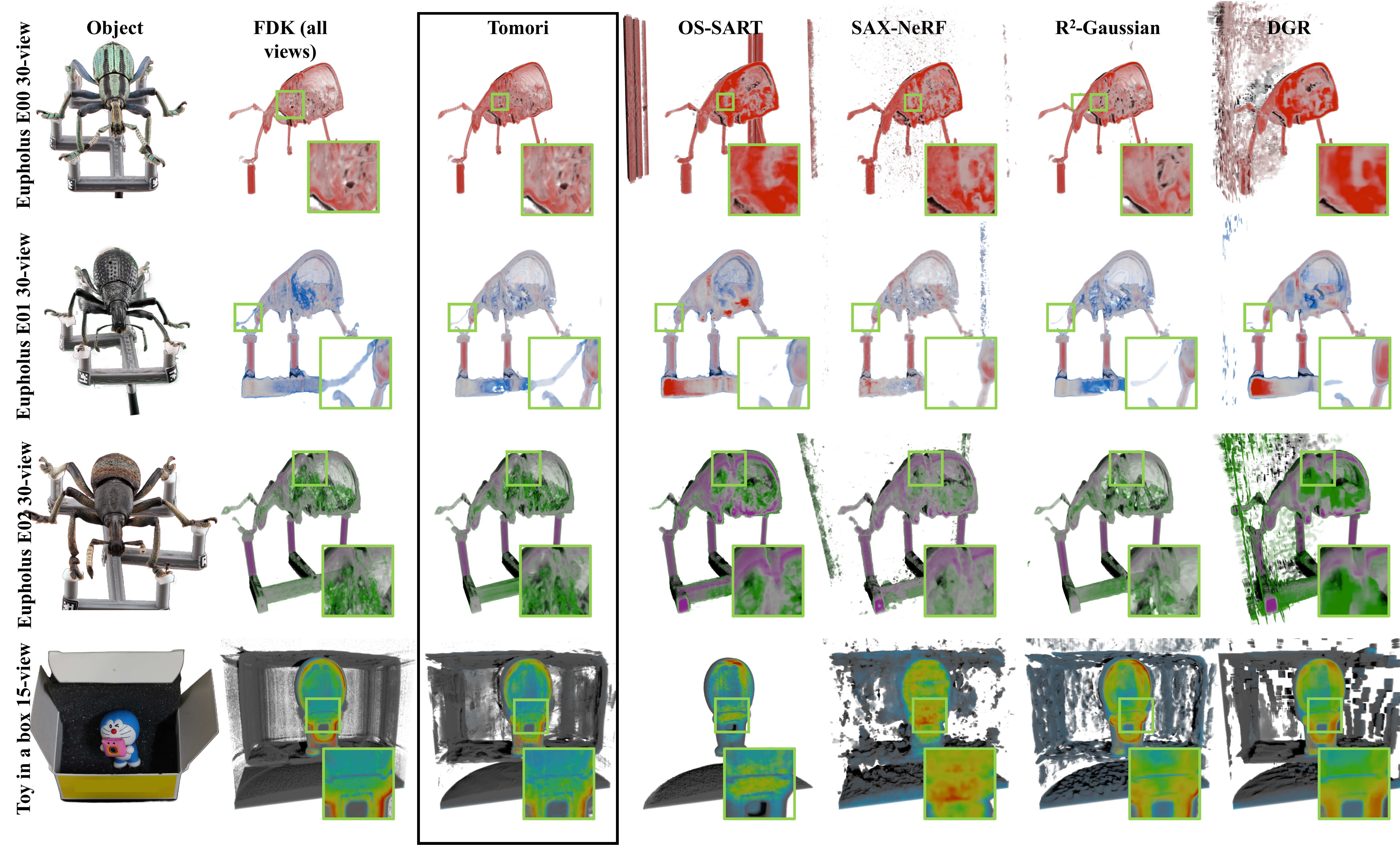}
    \caption{\textbf{Additional qualitative results on captured scenes (3D renderings).} For each case, we show one representative section with zoomed-in regions. These visualizations further demonstrate, from a volumetric perspective, how \methodName's hierarchical modeling suppresses sparse-view artifacts while preserving fine structural details. Intensity values are mapped to different color gradients for visualization.}
    \label{fig:suppl2}
\end{figure*}

We provide additional qualitative results complementing Figure~5 of the main paper. Figures~\ref{fig:supp0},~\ref{fig:supp} and~\ref{fig:suppp} shows slice-wise and projection-wise comparisons, while Figures~\ref{fig:suppl1} and~\ref{fig:suppl2} present 3D volumetric renderings of the reconstructed attenuation fields. Across these examples, \methodName recovers cleaner boundaries and more stable fine structures than the baselines, further illustrating the benefit of conditioning fine-scale refinement on measurement-supported coarse geometry. Our \textit{supplementary video} additionally provides dynamic 3D and slice-wise visualizations to facilitate comparison across viewpoints and reconstructed structures.


\section{Failure Analysis}
\label{sec:fail}

\begin{figure*}[t]
    \centering
    \includegraphics[width=1\linewidth, clip, trim={0 0 0 0}]{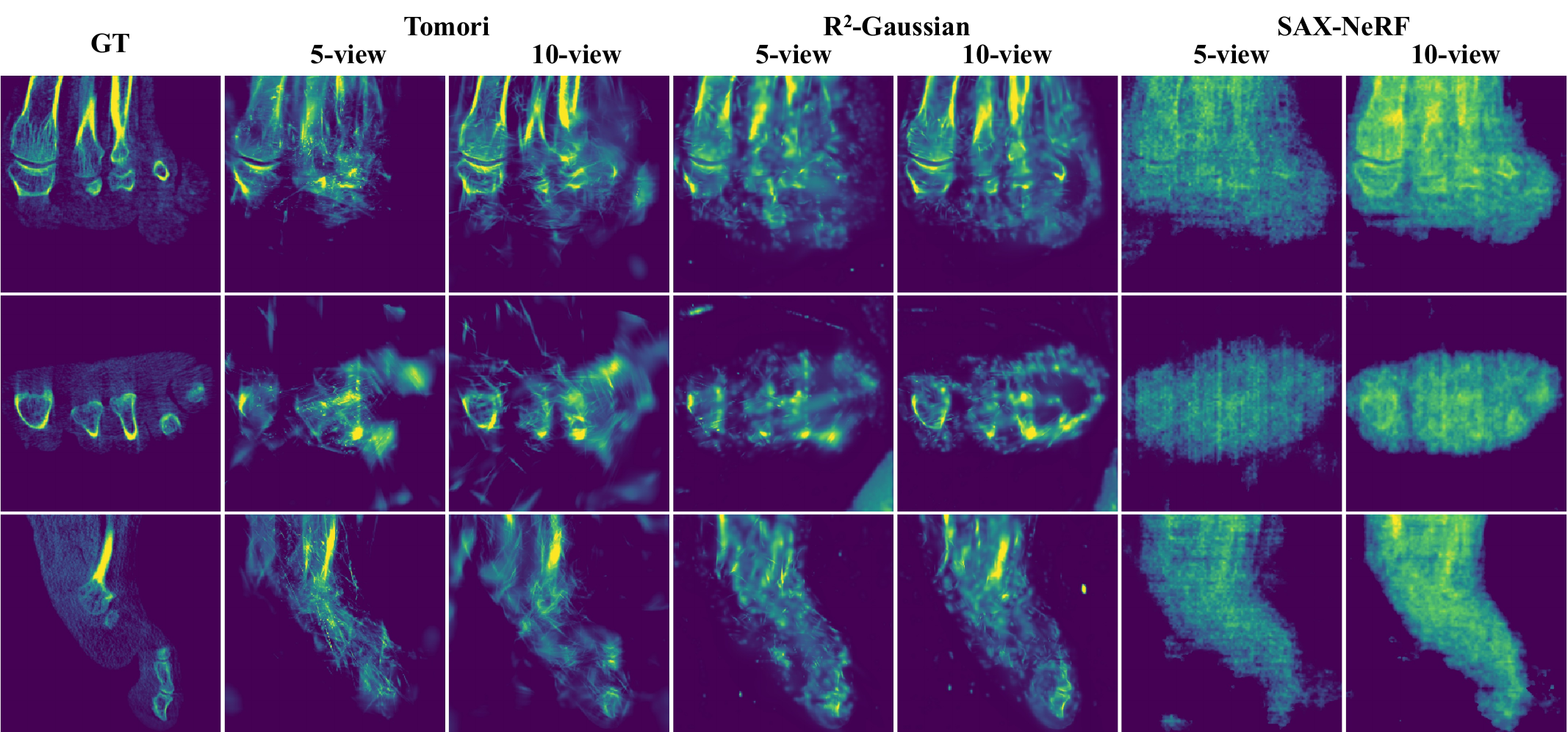}
    \caption{\textbf{Reconstructions under extreme angular sparsity.} We compare \methodName with R$^2$-Gaussian and SAX-NeRF given only 5 and 10 input views at even angular spacing. Intensity values are mapped to color for better visualization.}
    \label{fig:sparse}
\end{figure*}
\begin{figure*}[t]
    \centering
    \includegraphics[width=1\linewidth, clip, trim={0 0 0cm 0}]{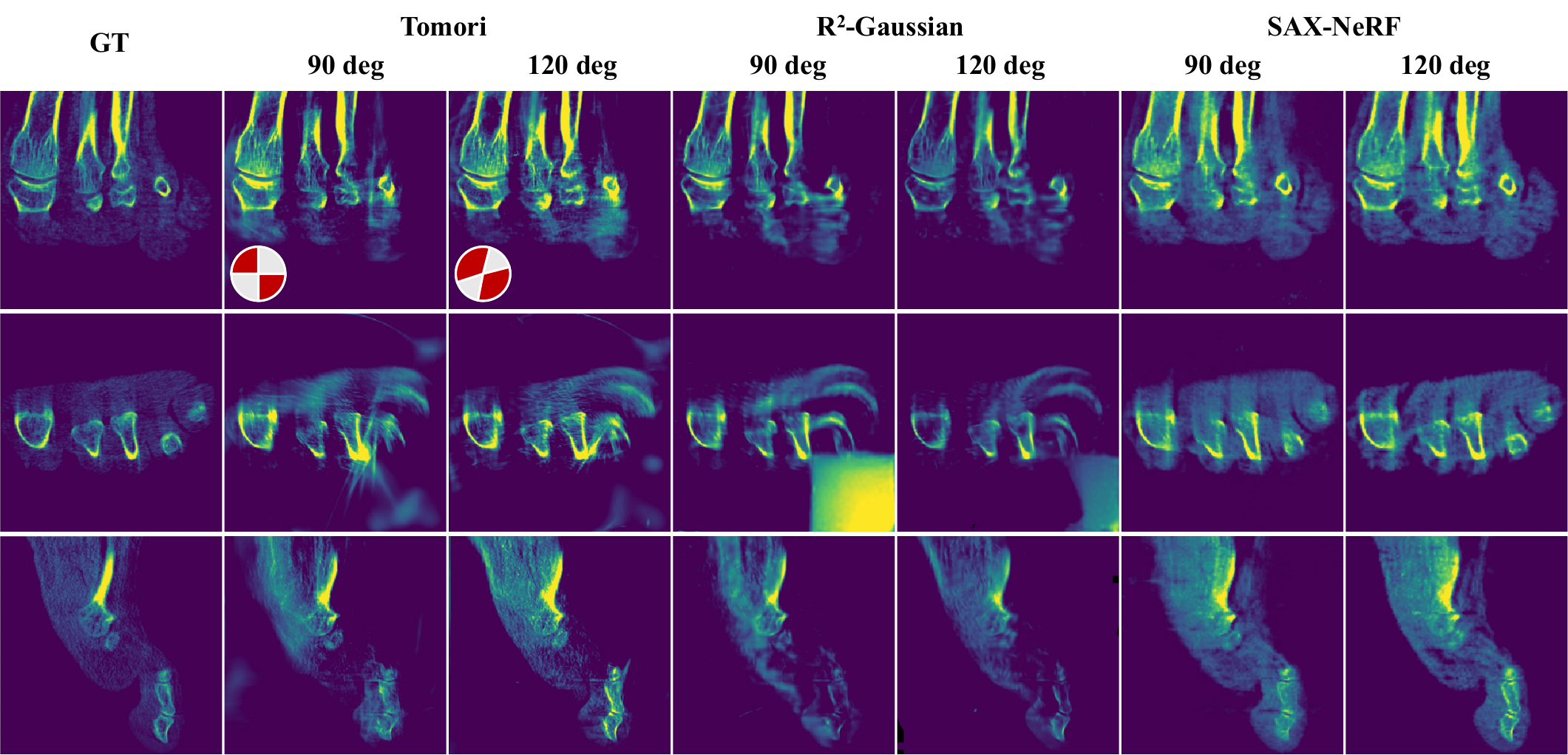}
    \caption{\textbf{Reconstructions under limited angular coverage.} We compare \methodName with R$^2$-Gaussian and SAX-NeRF given 30 input views evenly spaced within a limited arc of 90$^\circ$ or 120$^\circ$. The inset markers indicate the angular coverage of each setting, with input poses distributed inside the red regions. Intensity values are mapped to color for better visualization.}
    \label{fig:limitangle}
\end{figure*}

\begin{figure*}[t]
    \centering
    \includegraphics[width=1\linewidth, clip, trim={0 0 0cm 0}]{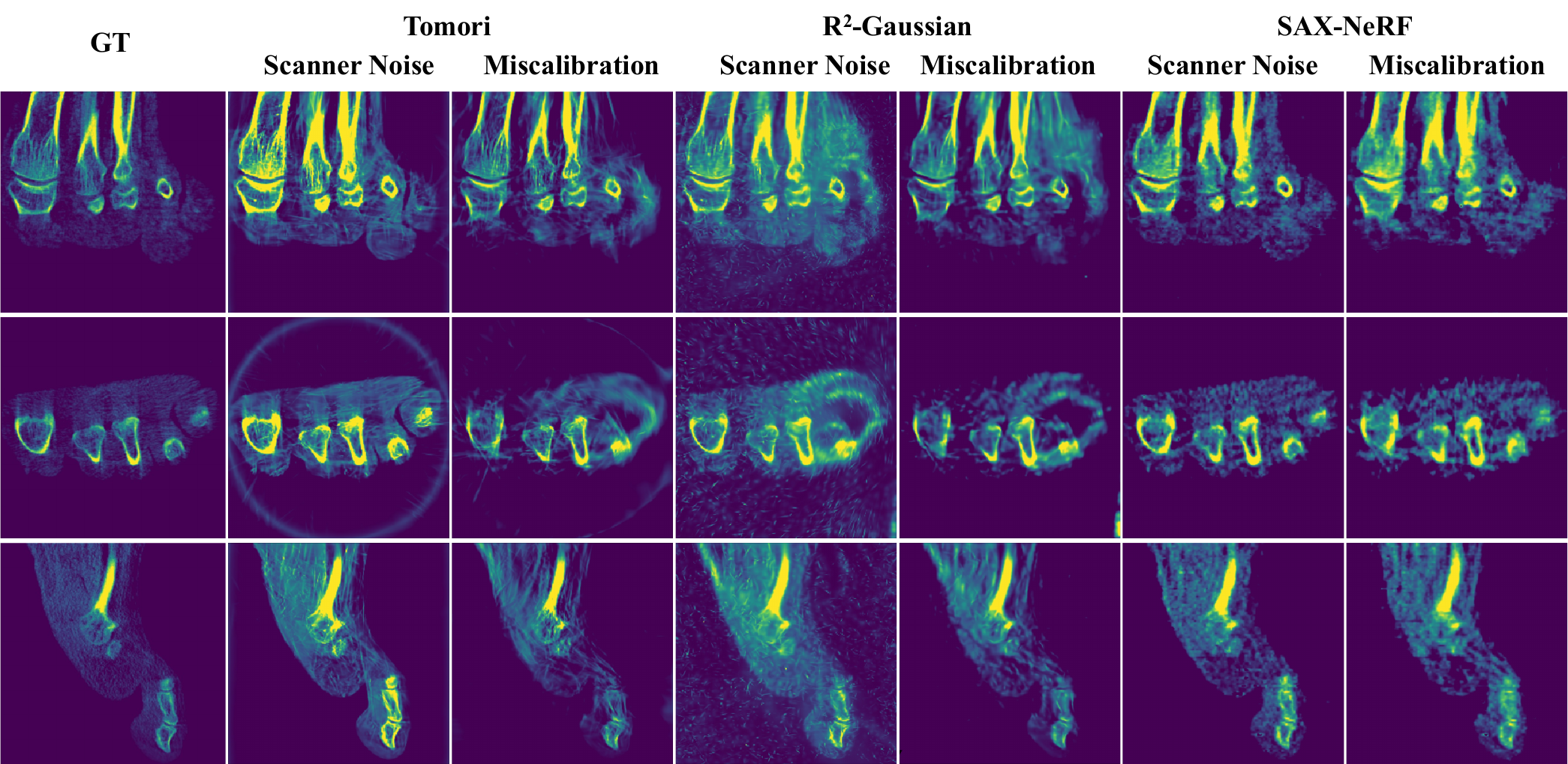}
    \caption{\textbf{Reconstructions under scanner noise and miscalibrations.} We compare \methodName with R$^2$-Gaussian and SAX-NeRF given 30 input views under scanner noise (simulated at 10\% dosage using the off-the-shelf framework of~\cite{yu2012development,vzabic2013low}) and geometric miscalibration (a random angular offset within $\pm$2.5$^\circ$ applied independently to each input view).}
    \label{fig:miscal}
\end{figure*}

\methodName assumes that coarse, low-frequency structure is sufficiently constrained by the available measurements to provide a stable anchor for fine-scale refinement. This section presents additional experimental results on challenging acquisition settings where this assumption becomes less valid. As expected, reconstruction quality gradually degrades as coarse structural information becomes increasingly insufficient. For qualitative comparison, we include the strongest Gaussian-splatting and NeRF baselines from the main paper, R$^2$-Gaussian~\cite{zha2024r} and SAX-NeRF~\cite{cai2024structure}.

\subsection{Extreme Sparsities}
Under extreme angular sparsity (\textit{e.g.}, fewer than 10 views), only the lowest-frequency band core near the spectral origin remains well-constrained. Because our base cutoff scales with view count as $\omega_0 = \frac{M}{\pi}$, the coarsest target $p^0 = \mathcal{F}(p^*;\omega_0)$ retains little more than the global object support, leaving the level-0 anchors themselves too little information to constrain their fine children. The representation ambiguity our hierarchy resolves at fine scales thus reappears at the coarsest scale, where no coarser anchor exists to resolve it. 

As shown in Fig.~\ref{fig:sparse}, \methodName consequently exhibits streaks similar to R$^2$-Gaussian. This convergence of failure modes is informative: it shows the residual error stems from missing angular information rather than our formulation, and that below this level no measurement-derived constraint can disambiguate the solution without external data-driven priors. SAX-NeRF suppresses streaks via the implicit smoothness prior of its network, but yields markedly blurrier results even near the isocenter, trading one artifact class for another rather than recovering information.

\subsection{Limited Angular Coverage}
Limited-angle acquisition breaks our assumption of a sparse but roughly uniform sampling over the circular trajectory, so spectral gaps grow with radial frequency rather than concentrating along particular orientations. As shown in Figure~\ref{fig:limitangle}, \methodName produces distortions in the missing-wedge directions. However, thanks to a constrained optimization process, \methodName preserves more bone contours and fine anatomical structures at both 90$^\circ$ and 120$^\circ$ coverage compared to other Gaussian-splatting baselines. With no constraint on where primitives may migrate, some would drift into the unobserved wedge and become unbounded during optimization, producing the bright artifacts seen in R$^2$-Gaussian. NeRF-based methods again avoid wedge-induced streaks through their continuous parameterization but shortcut the ill-posed optimization by blurring the reconstruction.

\subsection{Scanner Noise and Miscalibrations}
\paragraph{Scanner noise.} Our framework treats the band-limited targets $p^l$ as trustworthy summaries of coarse structure, implicitly assuming measurement errors are unstructured. Stochastic detector noise largely satisfies this: the low-pass filter $\mathcal{F}(\cdot;\omega_l)$ strongly attenuates it, so the coarse anchors stay reliable and the hierarchy is only mildly affected. The residual degradation appears as slight drift at object boundaries, where primitives absorb noise via a smooth average that eases projection fitting (Figure~\ref{fig:miscal}); this is far more pronounced for the baselines, with R$^2$-Gaussian showing substantial primitive drift and SAX-NeRF losing fine detail. Systematic errors behave differently. 

\paragraph{Geometric miscalibrations.} Geometric miscalibrations perturb the projection angles themselves, producing spatially coherent errors that are indistinguishable, from within the model, from true coarse geometry.  As shown in Figure~\ref{fig:miscal}, the result is a globally coherent geometric bias rather than incoherent artifacts, which affects not only \methodName, but also R$^2$-Gaussian and SAX-NeRF to varying degrees as well, indicating that angular calibration errors violate the forward model shared by all optimization-based methods.

\bibliography{aaai2027}

\end{document}